\documentclass[letterpaper]{article} 
\usepackage[preprint]{aaai2027} 
\usepackage[hyphens]{url} 
\usepackage{graphicx} 
\usepackage{natbib} 
\usepackage{caption} 
\usepackage{amsmath,amssymb}
\usepackage{array}
\usepackage{booktabs}
\usepackage{multirow}

\newcommand{\R}{\mathbb{R}}
\newcommand{\E}{\mathbb{E}}
\newcommand{\clip}{\operatorname{clip}}
\newcommand{\softplus}{\operatorname{softplus}}
\newcommand{\sigmoid}{\operatorname{sigmoid}}

\title{
SPARE: Learning Safety-Aware Shared Control of Quadrotors
}

\author{
    Haotian Wang\textsuperscript{\rm 1,2},
    Zhonghan Tang\textsuperscript{\rm 3,2},
    Chenhui Li\textsuperscript{\rm 2},
    Yubo Dong\textsuperscript{\rm 4,2},
    Yuyang Tian\textsuperscript{\rm 3,2},\\
    Zhen Dong\textsuperscript{\rm 1},
    Xin Peng\textsuperscript{\rm 1},
    Jianan Li\textsuperscript{\rm 2},
    Bin Zhao\textsuperscript{\rm 5,2},
    Zhigang Wang\textsuperscript{\rm 2}\corresponding
}
\affiliations{
    \textsuperscript{\rm 1}Fudan University \quad
    \textsuperscript{\rm 2}Shanghai AI Laboratory \quad
    \textsuperscript{\rm 3}University of Science and Technology of China\\
    \textsuperscript{\rm 4}Shanghai Jiao Tong University \quad
    \textsuperscript{\rm 5}Northwestern Polytechnical University\\
    23110240134@m.fudan.edu.cn, \{zhendong, pengxin\}@fudan.edu.cn, dongyubo@sjtu.edu.cn, tianyuyang@mail.ustc.edu.cn\\
    \{tangzhonghan, lichenhui, lijianan, zhaobin, wangzhigang\}@pjlab.org.cn
}

\begin{document}

\maketitle

\begin{abstract}
Quadrotor teleoperation in dense, unstructured environments is challenging because pilots must issue velocity commands while continuously managing local collision risk.
Shared control can reduce this burden where control authority is distributed between a pilot and an autonomous system to achieve safer execution.
Existing methods, like shared control in navigation or landing, often rely on predefined goals or task signals, leaving open how to learn local obstacle avoidance when the pilot continuously determines the desired motion.
We present SPARE, a shared control method for quadrotor obstacle avoidance assistance using end-to-end residual reinforcement learning.
Given local LiDAR observations and proprioceptive state, SPARE directly predicts a velocity correction and adds it to the original pilot command to form the assisted command. SPARE therefore requires no intent inference, global goal, or reference path.
SPARE augments PPO with a risk estimator to evaluate both the pilot and assisted commands, using them to regularize the actor update and shape the reward respectively. This allows the policy to better balance fidelity to the pilot with collision avoidance.
We train SPARE in Isaac Sim and evaluate it with a lightweight deployment velocity guard in Gazebo and on a physical quadrotor.
Across 600 simulation trials, SPARE achieves 88.0\% success (68.3\% without the guard), compared with 65.7\% for a standard PPO policy that directly predicts velocity, 58.8\% for a guarded control barrier function (CBF) filter, and 41.8\% for local MPC planning. It also lowers proximity exposure, preserves pilot intent more faithfully, and transfers directly to physical flight under LiDAR-equivalent perception, while outperforming CBF and MPC in a user study.
\end{abstract}

\begin{links}
    \link{Code}{https://github.com/SHAILAB-IPEC/SPARE}
\end{links}

\section{Introduction}

Unmanned aerial vehicles (UAVs) are increasingly expected to operate in
unstructured environments, such as narrow passages, inspection sites, and
collapsed buildings, where a human pilot may still need to determine the direction of flight as the task unfolds. In dense obstacle fields, however,
avoiding nearby obstacles places a substantial burden on the pilot, especially when the pilot has limited experience, visibility is degraded, or clearance is narrow.
Shared control provides a natural way to reduce this burden by allowing the pilot to specify the desired motion while an assistive controller adjusts each command based on nearby obstacles.
In general quadrotor teleoperation, these commands may be issued without a
predefined global goal or route. The central challenge is therefore to learn corrections from local observations that reduce collision risk while preserving the requested motion whenever the original command is safe.

Existing methods address only part of this problem.
Methods based on geometric models and online optimization construct local free-space representations, safe corridors, or command filters and then combine them with planning or control to produce safe motions
\cite{xu2018safe,liu2017planning,zhou2021egoplanner,tordesillas2022faster,liu2025slope}.
These methods provide explicit safety structures, but predefined planning objectives or control rules determine how the input command is modified.
Learning methods for shared control can instead acquire assistance policies from interaction and reduce the need to specify this relation manually. However, many of these methods assume that the policy can infer a goal, observe a known task state, or reason over a structured set of user intentions
\cite{dragan2013policy,javdani2018shared,backman2025novice}.
This assumption does not hold when the pilot continuously determines the desired motion through velocity commands and the assistance system observes only the current command and the local environment.

To address this gap, we present \textbf{Shared Pilot Assistance through Risk Estimation (SPARE)}, a safety-aware shared control method that learns a bounded correction to the pilot's current velocity command.
The policy receives the pilot command together with local LiDAR observations and the proprioceptive state, and adds the predicted correction to the original command to produce the assisted velocity.
This residual formulation retains the pilot command as the basis of control and requires no intent inference, global goal, or reference path.
SPARE learns the correction using separate estimates of the risks associated with executing the pilot and assisted commands under the same observation. During training, the risk of the pilot command adjusts the penalty for changing it, so safe commands remain largely unaltered while riskier commands can receive stronger corrections. The risk of the assisted command encourages the policy to produce modifications that make the resulting motion safer.

We optimize the residual policy in Isaac Sim using proximal policy optimization (PPO)~\cite{schulman2017ppo}, with the two risk estimates used to shape the reward and regularize the residual action. A procedural generator produces smooth command sequences independently of obstacle geometry to expose the policy to varied conflicts, while a curriculum gradually increases clutter density and rollout length. We evaluate the learned policy in Gazebo and deploy it on a physical quadrotor without further policy adaptation. During deployment, the assisted command passes through a lightweight distance-based velocity guard, which is not used during training and serves only as a final protective layer.

We evaluate SPARE in Gazebo against direct and guarded execution, a guarded CBF filter, an adapted Integrated Planning and Control (IPC) baseline~\cite{liu2025slope}, and a PPO baseline adapted from NavRL~\cite{xu2025navrl}. Across 600 paired trials, SPARE achieves 88.0\% success (68.3\% without the guard), compared with 65.7\% for NavRL\textsuperscript{\(\dagger\)}, 58.8\% for CBF, and 41.8\% for IPC, while reducing proximity exposure and preserving the requested motion more faithfully. An interactive user study and physical experiments under LiDAR-equivalent perception further validate the method. We make the following contributions:
\begin{itemize}
    \item We formulate local safety assistance for quadrotor velocity teleoperation as a shared control problem that requires no intent inference or predefined targets.

    \item We propose SPARE, a residual control method that uses paired risk estimates to reduce proximity exposure and improve completion while preserving the motion requested by the pilot.

    \item We show that SPARE outperforms learning, CBF, and planning baselines in simulation and a user study, and transfers to real flight under LiDAR-equivalent perception.
\end{itemize}

\begin{figure*}[t]
    \centering
    \includegraphics[width=0.93\textwidth]{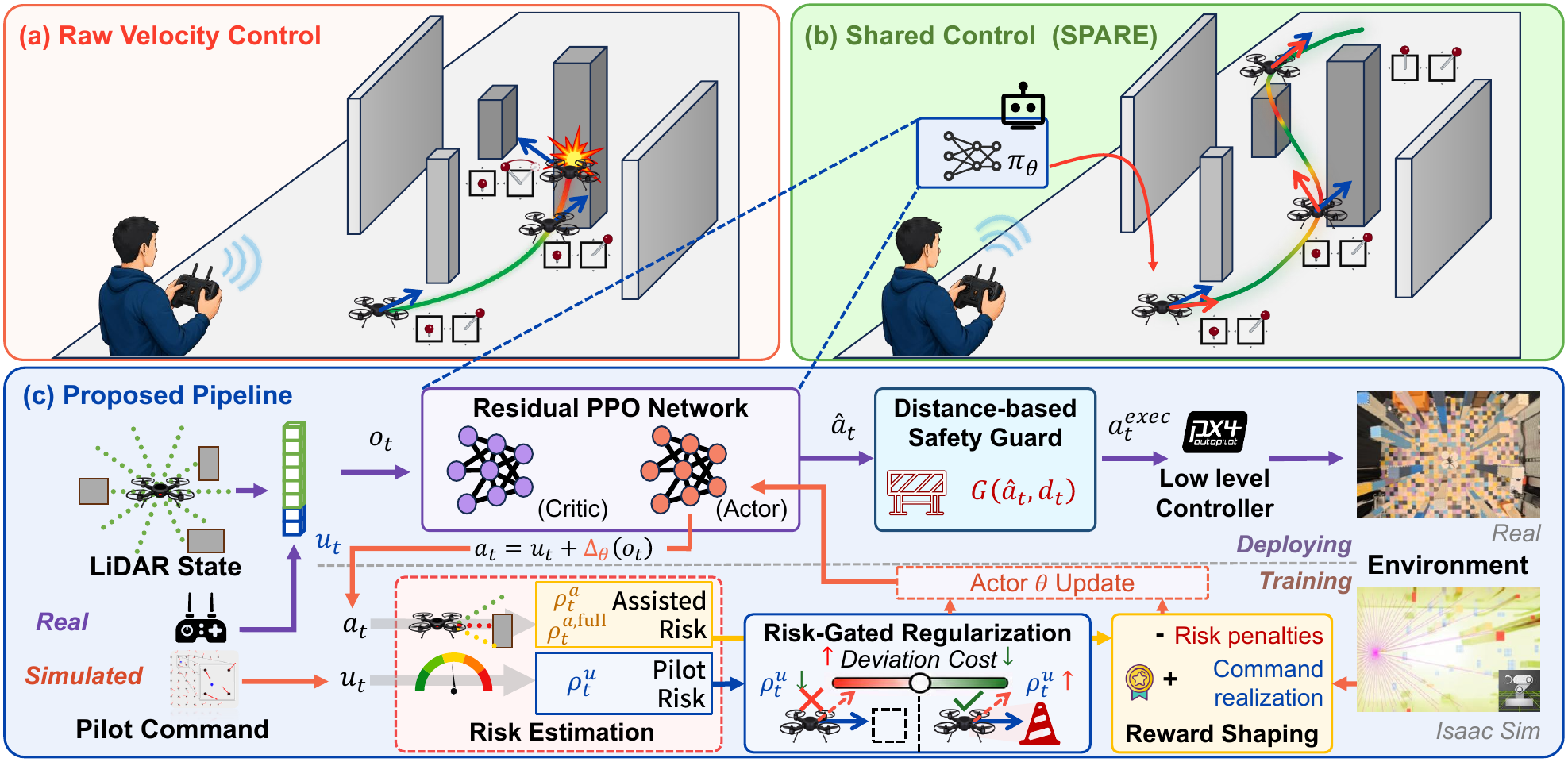}
    \caption{\textbf{Overview of the proposed SPARE framework.} (a) Direct execution of a pilot command can incur substantial local collision risk in clutter. (b) The learned policy assists the pilot by adding a correction in velocity-command space. (c) The proposed risk-gated residual reinforcement learning pipeline. One pilot stream \(u_t\) is active at a time (simulated in training or human RC at deployment).}
    \label{fig:method}
\end{figure*}

\section{Related Work}

\paragraph{Shared Control and Shared Autonomy.}
Shared control dynamically blends continuous human inputs with autonomous assistive commands to achieve a common task objective~\cite{abbink2018topology,marcano2020review}. It has been widely studied in assisted driving~\cite{wang2018driver,li2020indirect,wang2026human} and robotic manipulation~\cite{rakita2019shared,yow2023shared,chaubey2025minimal}. Classical methods commonly rely on predicting the operator's intent or goal from control inputs and blending autonomous assistance with the operator command~\cite{dragan2013policy,javdani2018shared,shi2024human}. More recent approaches use learning to reduce reliance on handcrafted arbitration or to adapt assistance through interaction~\cite{reddy2018shared,brilli2023monocular,tan2025optimal,yousefi2025shared}. Imitation and diffusion methods such as IDA~\cite{mcmahan2024ida} and FlashBack~\cite{sun2025flashback} learn assistance from offline demonstrations, which are difficult to collect broadly in cluttered flight where many safe maneuvers are valid. For UAV shared control, existing methods nevertheless often optimize task-specific objectives, including inspecting specific targets or landing at selected destinations~\cite{backman2023landing,backman2025novice}. SPARE instead assists the pilot's current velocity command using local sensing without requiring a predefined goal, route, or offline demonstrations.

\paragraph{Safety Assistance in UAV Control.}
A complementary line of work improves UAV teleoperation safety by filtering or reshaping pilot commands through explicitly designed safety mechanisms~\cite{xu2018safe,zhang2020haptic}. Existing systems have used visual servoing, haptic feedback, control barrier functions, and MPC-style filters to preserve pilot authority while enforcing local safety constraints~\cite{wang2020integrated,zhang2025haptic,liu2023safe}. Planning and integrated control methods further construct safe corridors or trajectory plans for cluttered and dynamic flight, including corridor planners~\cite{liu2017planning,gao2019flying,ding2019efficient}, EGO-Planner~\cite{zhou2021egoplanner}, FASTER~\cite{tordesillas2022faster}, EVA-Planner~\cite{quan2021evaplanner}, RAS~\cite{chen2023ras}, IPC~\cite{liu2025slope}, and DR-IPC~\cite{liu2026dripc}. These approaches provide interpretable safety structures, but their reliance on explicit geometry or online optimization can lead to conservative behavior or deadlocks in dense clutter~\cite{tordesillas2022faster}, where command filtering may stall the vehicle or impede progress. SPARE instead learns local corrections directly from pilot commands and local observations rather than solving an explicit trajectory optimization problem online.

\paragraph{Learning-Based UAV Control.}
UAV control learning has demonstrated strong reactive flight capabilities from local observations in cluttered environments~\cite{ross2013learning,loquercio2018dronet}. Imitation learning and reinforcement learning have been applied to monocular collision avoidance, high-speed flight, path following, and time-optimal navigation in dynamic scenes~\cite{sadeghi2017cad2rl,loquercio2021highspeed,rubi2021quadrotor,xu2025navrl,xiao2025time,gao2025openfly}. These works show that learned policies can reduce hand-engineered planning complexity and react rapidly to complex local geometry. However, they are typically formulated for autonomous flight, where the policy directly selects the vehicle action, rather than assistance that must respect pilot commands. To incorporate learning into assistive control, our work builds on residual policy learning~\cite{johannink2019residual,wen2025sacrrl}, where a learned policy predicts a correction to an existing command rather than replacing it. Residual learning has also been applied to robust quadrotor control and close-proximity docking~\cite{zhang2025proxfly}. 
The residual parameterization makes intervention magnitude explicit and therefore directly regularizable. 
Prior residual policy learning for UAV shared autonomy~\cite{schaff2020residual} also enforces general safety constraints such as avoiding crashes, but it relies on a co-trained virtual pilot with a known goal and applies uniform penalties on intervention. In contrast, SPARE operates without goal assumptions and couples local LiDAR risk estimation with risk-gated regularization to balance collision avoidance and command fidelity.

\section{Method}
\label{sec:method}

\subsection{Overview of SPARE}
\label{sec:method_overview}

Figure~\ref{fig:method}(c) summarizes the SPARE pipeline during training and deployment. At time \(t\), a single pilot velocity command \(u_t\) (procedurally simulated during training, or issued by a human operator at deployment) is combined with the LiDAR measurements and the proprioceptive state of the quadrotor to form the observation \(o_t\). The residual policy \(\pi_\theta\) uses this observation to parameterize a correction \(\Delta_\theta(o_t)\). 
At both training and deployment, SPARE combines \(\Delta_\theta(o_t)\) with \(u_t\) and maps the result through the bounded action distribution to obtain the assisted physical velocity command, denoted \(a_t\) in training and \(\hat a_t\) in deployment.
During training, the original command \(u_t\) and assisted command \(a_t\) are processed by the risk estimation and reward computation modules, which provide the signals used to update the PPO actor and critic. 
During deployment, a safety guard uses the obstacle distance \(d_t\) to convert \(\hat a_t\) into the final command \(a_t^{\mathrm{exec}}\) sent to the low-level controller. Risk estimation and the critic are not required at deployment.

\subsection{Residual Assistance Policy}
\label{sec:residual_policy}

Within the actor--critic framework of PPO, we parameterize the actor as a residual policy over the pilot command. Rather than predicting a complete velocity command, the actor predicts a correction in normalized velocity space. Let \(\mathcal N\) map each component of a physical velocity command to \([0,1]\), and let \(\mathcal N^{-1}\) denote the corresponding inverse mapping. We represent each component of the assisted command with a Beta distribution, which keeps the sampled action within the prescribed velocity limits. Given the observation \(o_t\), the actor outputs a residual \(\Delta_\theta(o_t)\). Adding this residual to the normalized pilot command determines the mode of the action distribution,
\begin{equation}
m_t =
\operatorname{clip}\!\left(
\mathcal N(u_t) + \Delta_\theta(o_t),
\epsilon, 1-\epsilon
\right),
\label{eq:residual_mode}
\end{equation}
where \(\epsilon\) keeps the mode away from the boundaries of the Beta distribution. This construction makes \(u_t\) the explicit reference for assistance. A zero residual recovers the pilot command, while a nonzero residual represents the correction introduced by the actor.

During training, the policy samples a normalized action
\(\bar a_t \sim \pi_\theta(\cdot \mid o_t)\) and maps it to the physical velocity space as
\(a_t = \mathcal N^{-1}(\bar a_t)\). During deployment, we use the mode of the distribution and obtain
\(\hat a_t = \mathcal N^{-1}(m_t)\). At each step, we measure the systematic deviation from the pilot command using
\begin{equation}
D_t =
\left\|
m_t - \mathcal N(u_t)
\right\|_2^2.
\label{eq:residual_deviation}
\end{equation}
Unlike sampling variation during training, \(D_t\) is evaluated from the deterministic mode \(m_t\) of the Beta policy conditioned on \((o_t, u_t)\) rather than a sampled action \(\bar a_t\). It therefore directly measures the correction encoded by the actor without requiring a separate pilot distribution. Section~\ref{sec:reward} uses this quantity to regulate the magnitude of assistance according to the estimated risk of the pilot command. Following prior work on bounded continuous policies~\cite{chou2017beta,xu2025navrl}, we derive the Beta parameters from \(m_t\). The parameter conversion and the definition of \(\mathcal N\) are provided in Appendix~\ref{sec:app_policy}.

\subsection{Paired Command Risk Estimation}
\label{sec:dynamic_risk}

SPARE evaluates the local collision risk associated with a candidate velocity command \(q\) from the current LiDAR observation and vehicle motion in the same yaw-aligned local frame. We separate the risk induced by \(q\) from the immediate risk inherited from the current state. The first component allows different commands to be compared under the same observation, while the second accounts for limited clearance and ongoing motion that cannot be removed immediately.

Each LiDAR return \(j\) is represented by its range \(r_{t,j}\) and unit
direction \(e_{t,j}\). For nonzero \(q\), we consider rays whose angular separation from the
direction of \(q\), denoted by \(\angle(e_{t,j},q)\), does not exceed the cone
half-width \(\phi\). The projected speed \(q^\top e_{t,j}\) determines how
quickly the command reduces the clearance along ray \(j\). We estimate the
corresponding time to contact and command risk as
\begin{equation}
\begin{aligned}
\tau_{t,j}(q)
&=
\frac{[r_{t,j}-d_{\mathrm{safe}}]_+}
{\max\{q^\top e_{t,j},\varepsilon_c\}},\\
\rho_t(q)
&=
\max_{j:\,\angle(e_{t,j},q)\leq\phi}
\omega_{t,j}(q)
\max\!\left\{
R_d(r_{t,j}),
R_\tau\!\left(\tau_{t,j}(q)\right)
\right\}.
\end{aligned}
\label{eq:command_risk}
\end{equation}
Here, \(d_{\mathrm{safe}}\) is the desired obstacle clearance,
\([x]_+=\max\{x,0\}\), and \(\varepsilon_c>0\) keeps the denominator positive.
The functions \(R_d\) and \(R_\tau\) map distance and time-to-contact values
in \([0,1]\), with smaller values producing higher risk. The alignment weight
\(\omega_{t,j}(q)\in[0,1]\) decreases with the angular separation from \(q\).
When \(\|q\|_2=0\) or the cone contains no rays, we set \(\rho_t(q)=0\).
Taking the maximum prevents a critical obstacle from being obscured by safer
LiDAR returns. All risk parameters are determined by quadrotor geometry and braking kinematics and remain fixed across all simulation and physical experiments.

The command risk does not capture danger that persists before a new command
takes effect. Let \(\rho_{\mathrm{prox},t}=\max_j R_d(r_{t,j})\) denote the
proximity risk over all LiDAR returns. We denote the current vehicle velocity
by \(v_t\) and define \(\rho_{\mathrm{vel},t}=\rho_t(v_t)\), which measures the
risk associated with the ongoing motion. The resulting delay risk and the full
risk of a candidate command are
\begin{equation}
\begin{aligned}
\rho_{\mathrm{delay},t}
&= \max\{\rho_{\mathrm{prox},t},\rho_{\mathrm{vel},t}\},\\
\rho_t^{\mathrm{full}}(q)
&= \max\{\rho_t(q),\rho_{\mathrm{delay},t}\}.
\end{aligned}
\label{eq:full_risk}
\end{equation}
The delay risk depends only on the current state and is therefore shared
by the commands evaluated at time \(t\).

SPARE applies the same command risk estimator to the pilot
command \(u_t\) and the assisted command \(a_t\) in training:
\begin{equation}
\rho_t^u=\rho_t(u_t),
\qquad
\rho_t^a=\rho_t(a_t),
\qquad
\rho_t^{a,\mathrm{full}}
=\rho_t^{\mathrm{full}}(a_t).
\label{eq:paired_risk}
\end{equation}
The superscripts \(u\) and \(a\) identify the pilot and assisted commands, respectively. Because \(\rho_t^u\) and \(\rho_t^a\) exclude the delay risk, their comparison isolates the effect of the actor correction. The full assisted risk \(\rho_t^{a,\mathrm{full}}\) instead measures the total danger that remains when \(a_t\) is executed, preventing an assisted command from being treated as safe merely because it improves upon a more dangerous pilot input.

\subsection{Risk-Gated Residual Policy Learning}
\label{sec:reward}

SPARE uses the estimated risks in two complementary training signals. The rollout reward evaluates the assisted command sampled during interaction to encourage safe execution of the requested motion, while a separate regularizer determines how strongly the actor remains anchored to the pilot command.

Let \(r_{\mathrm{task},t}\) measure how closely the current vehicle velocity realizes the pilot command in the world frame. We modulate this term using \(g_f(\rho_t^u)=\clip(1-0.5\rho_t^u, 0.35, 1)\), a nonnegative function that decreases as the risk of the pilot command increases. The rollout reward is
\begin{equation}
\begin{aligned}
r_t
={}&
g_f(\rho_t^u)r_{\mathrm{task},t}
-w_{\mathrm{rel}}[\rho_t^a-\rho_t^u]_+\\
&-w_{\mathrm{abs}}\rho_t^{a,\mathrm{full}}
-w_{\mathrm{delay}}\rho_{\mathrm{delay},t}
+r_{\mathrm{aux},t}.
\end{aligned}
\label{eq:tf_reward}
\end{equation}
The weights \(w_{\mathrm{rel}}=1.5\), \(w_{\mathrm{abs}}=0.4\), and
\(w_{\mathrm{delay}}=0.3\) scale the relative, full, and delay risk
penalties, respectively. The relative term discourages corrections that are
more dangerous than the original pilot input. The full risk penalizes the
danger that remains when the assisted command is executed, while the delay term
places additional emphasis on imminent risk caused by the current motion. The
auxiliary reward \(r_{\mathrm{aux},t}\) contains the standard terms for stable
flight and episode termination.

The rollout reward evaluates sampled actions through their returns, but it does
not directly constrain the center of the policy distribution. We therefore
weight the modal deviation \(D_t\), defined in
Eq.~\eqref{eq:residual_deviation}, using a separate gate
\(g_\Delta(\rho_t^u)\). Let \(\theta\) denote the actor parameters, and let
\(\mathcal J_{\mathrm{PPO}}^{\mathrm{clip}}(\theta)\) denote the standard
clipped PPO surrogate objective to be maximized~\cite{schulman2017ppo}. The
actor loss minimized during training is
\begin{equation}
\mathcal L_\pi(\theta)
=
-\mathcal J_{\mathrm{PPO}}^{\mathrm{clip}}(\theta)
+
\lambda_\Delta
\mathbb E_t
\left[
g_\Delta(\rho_t^u)D_t
\right].
\label{eq:ppo_reg_loss}
\end{equation}
Here, \(\lambda_\Delta\geq0\) controls the strength of residual
regularization.

Both \(g_f\) and \(g_\Delta\) decrease with \(\rho_t^u\) using different functional forms. The reward gate \(g_f\) adjusts the emphasis on command realization, whereas the deviation gate \(g_\Delta\) controls how strongly the actor is anchored to \(u_t\). Because \(D_t\) is computed from the distribution mode rather than a sampled action, the regularizer constrains systematic corrections without penalizing stochastic exploration. A safe pilot command incurs a larger deviation cost and keeps the policy close to the requested motion, whereas riskier commands relax this constraint so that the actor can apply stronger corrections. Since \(g_\Delta\) depends only on \(\rho_t^u\), the actor cannot reduce its intervention cost by altering its own output. The regularizer affects only the actor, while the critic and advantage estimates remain determined by the rollout reward. Definitions of \(g_\Delta\), \(r_{\mathrm{task},t}\), and \(r_{\mathrm{aux},t}\) are provided in Appendix~\ref{sec:app_objective}.

\subsection{Training and Deployment}
\label{sec:curriculum}

We train SPARE in Isaac Sim via OmniDrones~\cite{xu2024omnidrones} in tunnels with randomized vertical obstacles.

\paragraph{Simulated Pilot Commands.}
Collecting large-scale human teleoperation across more than \(10^9\) reinforcement learning steps is impractical, and human pilots instinctively avoid obstacles, which leaves high-risk conflict states undersampled. Training therefore requires synthetic pilot commands that are smooth enough to resemble joystick input while covering a broad 3D velocity space. We generate these commands using temporally correlated Perlin noise~\cite{lagae2010procnoise}, with independent channels controlling the three velocity components. Varying the frequency, filtering strength, and joystick deadband produces diverse command sequences, while a persistent longitudinal bias keeps the quadrotor moving forward without a target or route. Because the generator operates independently of obstacle geometry, the resulting traces naturally produce conflicts in which the policy must learn whether to preserve or correct the pilot command.

\paragraph{Curriculum Training.}
Training begins in environments with sparse clutter, where the policy first
learns stable command realization and basic obstacle response. The obstacle
density is then increased, and the final stage uses the densest training
environments and longer rollouts to expose the policy to sustained sequences of command conflicts. The reward structure and risk estimator remain unchanged throughout the
curriculum, while selected PPO parameters and the regularization weight are scheduled to maintain stable learning. The
detailed environment construction, stage definitions, and hyperparameter schedules are included in Appendix~\ref{sec:app_curriculum}.

\paragraph{Post-Policy Guard at Deployment.}
At deployment, the deterministic modal command \(\hat a_t\) is processed by a lightweight distance-based velocity guard
\(a_t^{\mathrm{exec}}=G(\hat a_t,d_t)\) before being sent to the low-level
controller. Here, \(d_t\) is the obstacle clearance in the forward sector of
\(\hat a_t\). When this clearance enters the guard region, \(G\) suppresses the component of
the current command that would further reduce clearance and, as the obstacle is
approached, forces the quadrotor to decelerate to a hover.
Clearance-increasing motion remains admissible, and full policy execution
resumes once \(d_t\) rises above the intervention threshold.
The guard serves only as a final protective layer in near-obstacle emergencies. It neither generates escape maneuvers nor provides a standalone guarantee of collision avoidance, leaving sustained directional corrections to the learned policy.

\section{Experiments}
\label{sec:experiments}

We evaluate SPARE in unseen cluttered simulation environments, an interactive user study, and physical flight experiments. Our evaluation investigates whether SPARE resolves local conflicts between pilot commands and nearby obstacles while preserving safe motion, how it compares with learning, safety filter, and planning baselines, and how each component contributes to overall performance.

\subsection{Experimental Setup and Metrics}
\label{sec:eval_setup}

\paragraph{Simulation Benchmark.}
Inspired by the cluttered navigation and inspection settings
in~\cite{xu2025navrl,liu2025slope}, we construct a Gazebo
tunnel-traversal benchmark spanning
\(20\,\mathrm{m}\times12\,\mathrm{m}\times10\,\mathrm{m}\) with
13--15 randomly placed cylindrical and box obstacles and a
\(3\,\mathrm{m}\) obstacle-free buffer around the initial position.
A trial succeeds if the quadrotor crosses the terminal plane at \(x=18\,\mathrm{m}\) before collision or a \(60\,\mathrm{s}\) timeout.
This condition is used only for evaluation and is not provided to any method.
We generate held-out command streams using the same procedural generator as in training, combining a positive longitudinal tendency with smooth lateral and vertical variations. All methods are evaluated on 600 paired trials across 60 independently generated Gazebo maps and 10 command streams, with a maximum command speed of \(2.0\,\mathrm{m/s}\). To filter rare Gazebo and PX4 middleware stalls equally across methods, we record the better of two identical runs per trial.

\begin{table}[!t]
    \centering
    \small
    \setlength{\tabcolsep}{1.0mm}
    \caption{Main results across 600 paired Gazebo trials.}
    \label{tab:main_results}
    \begin{tabular}{lcccccc}
\toprule
\multirow{2}{*}{Method} 
& \multirow{2}{*}{SR(\%)$\uparrow$} 
& \multicolumn{3}{c}{TCR@$\rho$} 
& \multirow{2}{*}{CRR$\downarrow$} 
& \multirow{2}{*}{AST$\downarrow$} \\
\cmidrule(lr){3-5}
& & $1$m & $2$m & $5$m & & \\
\midrule
SPARE (full)
& \textbf{88.0} & 0.23 & 0.27 & \textbf{0.67} & \textbf{0.216} & \textbf{20.26} \\
SPARE w/o Guard
& 68.3 & \textbf{0.28} & \textbf{0.32} & 0.65 & 0.257 & 21.42 \\
\midrule
NavRL\textsuperscript{\(\dagger\)}
& 65.7 & 0.15 & 0.18 & 0.42 & 0.448 & 29.70 \\
CBF (Guarded)
& 58.8 & 0.14 & 0.16 & 0.41 & 0.560 & 40.04 \\
IPC 
& 41.8 & 0.05 & 0.11 & 0.29 & 0.493 & 47.86 \\
Guarded Exec.
& 18.5 & 0.10 & 0.12 & 0.42 & 0.751 & 28.18 \\
Direct Exec.
& 17.7 & 0.10 & 0.12 & 0.42 & 0.752 & 27.55 \\
\bottomrule
\end{tabular}

\end{table}

\paragraph{Baselines.}
We compare SPARE (both full and without its deployment guard) against five baselines spanning no assistance, lightweight protection, safety filtering, planning and control, and learning-based control:
\begin{itemize}
    \item \textbf{Direct Execution} applies the pilot velocity command without modification.

    \item \textbf{Guarded Execution} applies only SPARE's deployment guard, isolating final-layer protection.

    \item \textbf{CBF (Guarded)} applies a myopic control barrier function filter in velocity space, paired with the same guard as SPARE.

    \item \textbf{IPC} adapts a strong obstacle avoidance pipeline~\cite{liu2025slope} with native planning and MPC safety constraints.

    \item \textbf{NavRL\textsuperscript{\(\dagger\)}} is adapted from NavRL~\cite{xu2025navrl} by treating the pilot command as a local target for a PPO policy that predicts the full velocity, using the same observations, training setup, and guard as SPARE.
\end{itemize}

\paragraph{Evaluation Metrics.}
We evaluate each method in terms of task completion, local proximity exposure, and preservation of the commanded motion. Success rate (SR) is the fraction of trials completed without collision or timeout, while average success time (AST) is the mean traversal time over successful trials. To capture local proximity exposure beyond terminal collisions, collision-risk rate (CRR) records the fraction of flight time for which the nearest obstacle lies within \(1.0\,\mathrm{m}\). Furthermore, we adapt trajectory coverage rate (TCR) from HUGE-Bench~\cite{guo2026hugebench} to measure spatial agreement with the commanded motion over all trials:
\begin{equation}
\mathrm{TCR@}\rho
=
\frac{1}{N}
\sum_{i=1}^{N}
\mathbf{1}
\left[
\min_{q\in T_{\mathrm{exec}}}
\|p_i-q\|_2 < \rho
\right],
\label{eq:tcr}
\end{equation}
where \(T_{\mathrm{cmd}}=\{p_i\}_{i=1}^{N}\) is the command-induced reference
trajectory and \(T_{\mathrm{exec}}\) is the executed trajectory.

\subsection{Main Results}
\label{sec:main_results}

\paragraph{Overall Performance.}
Table~\ref{tab:main_results} reveals a clear performance hierarchy across the assistance strategies. Guarded Execution improves completion only marginally over Direct Execution, confirming that passive braking alone cannot resolve sustained conflicts in clutter. IPC improves safety (41.8\% SR), but its conservative detours lead to the lowest trajectory coverage and slowest traversal. Guarded CBF prevents collisions altogether (0 crashes), yet suffers 247 timeouts and high proximity exposure; under persistent conflicting inputs, reactive filtering repeatedly brakes or stalls into deadlocks.

Among learning methods, NavRL\textsuperscript{\(\dagger\)} raises completion to 65.7\% but still leaves high proximity exposure. Even without the deployment guard, SPARE reaches 68.3\% SR (186 crashes and 4 timeouts), outperforming every guarded baseline while achieving the highest TCR@1\,m and 2\,m. The learned residual policy thus avoids obstacles independently through proactive detours rather than stalling. Adding the deployment guard raises full SPARE to 88.0\% SR (22 crashes and 50 timeouts) with the lowest CRR and shortest traversal time, confirming that emergency braking complements the learned policy. All 95\% paired bootstrap intervals on continuous metrics exclude zero, and the completion gain over NavRL\textsuperscript{\(\dagger\)} is statistically significant (McNemar test, \(p=1.47\times10^{-18}\)).

\begin{figure*}[t]
    \centering
    \includegraphics{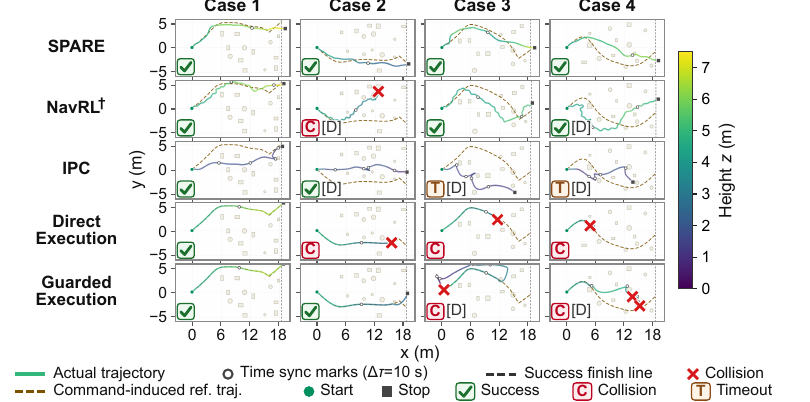}
    \caption{\textbf{Qualitative comparison under increasing conflicts between commanded motion and local obstacles.}
    Executed trajectories are shown as solid curves colored by height, and command-induced reference trajectories as dashed curves.
    Open circles mark \(10\,\mathrm{s}\) intervals from the start of each trial, and more markers indicate a longer execution.
    Outcome badges denote success (\(\checkmark\)), collision (C), and timeout (T), with ``[D]'' marking a pronounced spatiotemporal mismatch.}
    \label{fig:trajectory_examples}
\end{figure*}

\paragraph{Qualitative Analysis.}
Figure~\ref{fig:trajectory_examples} compares executed trajectories with the command-induced references. Direct Execution collides in Cases~2--4, while Guarded Execution handles Case~2 but cannot sustain the corrections required in Cases~3--4. NavRL\textsuperscript{\(\dagger\)} succeeds in three cases, but collides in Case~2 and exhibits a pronounced spatiotemporal mismatch in Case~4; directly predicting the full velocity can avoid some obstacles, yet it is more prone to unnecessary deviations from pilot commands. IPC remains collision-free, but slow detours and local backtracking in Cases~3--4 cause the trajectory to lag behind the changing reference and time out. SPARE remains close to the command-induced references where feasible. It applies decisive local corrections when conflicts arise and returns toward the commanded motion after passing obstacles, completing all four cases.

\subsection{Ablation Study}
\label{sec:ablations}

\begin{table}[!t]
    \centering
    \scriptsize
    \setlength{\tabcolsep}{2.2pt}
    \caption{Ablation results (5 seeds \(\times\) 200 paired trials, mean \(\pm\) SD).}
    \label{tab:ablations}
    \begin{tabular}{@{}lccccc@{}}
\toprule
\multirow{2}{*}{Variant}
& \multirow{2}{*}{SR (\%)$\uparrow$}
& \multicolumn{3}{c}{TCR@$\rho$}
& \multirow{2}{*}{CRR$\downarrow$} \\
\cmidrule(lr){3-5}
& & $1$m & $2$m & $5$m & \\
\midrule
\textbf{SPARE (full)}
& \textbf{82.5$\pm$7.8} & \textbf{.245$\pm$.022} & .285$\pm$.022 & \textbf{.683$\pm$.019} & .250$\pm$.048 \\
\midrule
Fixed-weight reg.
& 72.8$\pm$6.9 & .221$\pm$.100 & \textbf{.317$\pm$.024} & .614$\pm$.008 & \textbf{.230$\pm$.014} \\
No regularizer
& 64.1$\pm$21.3 & .231$\pm$.142 & .311$\pm$.100 & .618$\pm$.138 & .258$\pm$.021 \\
No curriculum
& 71.6$\pm$6.2 & .188$\pm$.110 & .253$\pm$.075 & .481$\pm$.071 & .266$\pm$.026 \\
No follow term
& 45.9$\pm$26.7 & .140$\pm$.128 & .183$\pm$.118 & .419$\pm$.012 & .337$\pm$.042 \\
No risk terms
& 58.5$\pm$13.5 & .221$\pm$.016 & .308$\pm$.059 & .530$\pm$.113 & .325$\pm$.071 \\
\bottomrule
\end{tabular}

\end{table}

Table~\ref{tab:ablations} reports ablation results averaged over five independent training seeds on a shared 200-trial subset. Replacing the risk-gated regularizer with a fixed weight, analogous to the uniform penalty of Schaff and Walter~\shortcite{schaff2020residual}, reduces completion and coverage at 5\,m despite slightly lower CRR from uniform conservatism. Removing the regularizer altogether lowers completion further and introduces large variance across seeds, showing that risk-conditioned gating stabilizes training. Omitting curriculum training degrades both completion and coverage across all thresholds. Finally, removing either the command realization reward or the risk penalties causes the largest drops in performance, confirming that both terms are essential for balancing safety and intent preservation.

\subsection{Interactive Human User Study}
\label{sec:user_study}

\begin{table}[!t]
    \centering
    \footnotesize
    \setlength{\tabcolsep}{1.0mm}
    \caption{User study (\(N=10\), 1--7 scale): mean (median) for Control, Safety, Effort; mean \(\pm\) SD for composite score.}
    \label{tab:user_study}
    \begin{tabular}{@{}lcccc@{}}
\toprule
Method & Control$\uparrow$ & Safety$\uparrow$ & Effort$\downarrow$ & Composite$\uparrow$ \\
\midrule
SPARE & \textbf{5.3 (6.0)} & \textbf{5.5 (6.0)} & \textbf{2.5 (2.0)} & \textbf{16.30$\pm$3.20} \\
CBF   & 4.4 (5.0) & 5.3 (5.5) & 3.3 (3.0) & 14.40$\pm$3.31 \\
IPC   & 3.7 (3.0) & 3.5 (2.5) & 4.4 (4.5) & 10.80$\pm$4.87 \\
\bottomrule
\end{tabular}

\end{table}

Procedural command streams provide controlled evaluation across large benchmarks, but they do not capture human adaptation or perceived workload during live teleoperation. We therefore conducted an exploratory interactive simulation study with 10 participants, comprising 6 novices and 4 experienced UAV operators. Each participant flew three cluttered tunnel trials per method under SPARE, guarded CBF, and IPC. After each condition, participants rated the assistance on 7-point Likert scales across \emph{Control} (alignment with pilot intent, higher is better), \emph{Safety} (reliable obstacle avoidance without active intervention, higher is better), and \emph{Effort} (perceived operator workload, lower is better). We also report a composite score defined as \(\text{Control}+\text{Safety}+(8-\text{Effort})\), with a maximum value of 21.

As summarized in Table~\ref{tab:user_study}, SPARE ranks highest across all dimensions and achieves the strongest composite score (16.30 compared with 14.40 for CBF and 10.80 for IPC). While CBF provides strong perceived safety, participants reported lower control alignment and higher effort, reflecting its intrusive braking and frequent stalling in clutter. IPC received the lowest ratings across all metrics, consistent with its sluggish detours and response lag. By contrast, SPARE matches and slightly exceeds CBF in perceived safety while preserving pilot intent more faithfully and reducing workload for both novice and experienced pilots.

\subsection{Real-World Flight Validation}
\label{sec:real_world}

\begin{figure}[!t]
    \centering
    \includegraphics[width=0.95\columnwidth]{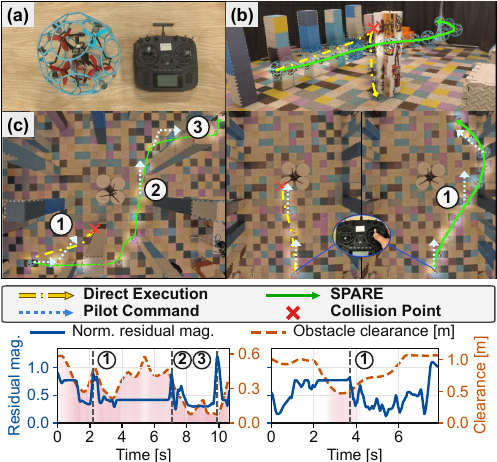}
    \caption{Physical flight validation with 30\,Hz live human RC input.
    (a) Lightweight quadrotor platform and pilot interface.
    (b--c) Oblique and top-down views of two scenarios. Normalized residual (solid blue) and clearance (dashed orange) are plotted below, with darker shading for higher risk and numbered circles for command events.}
    \label{fig:real_world}
\end{figure}

To examine direct control transfer from simulation, we deploy SPARE on the quadrotor shown in Figure~\ref{fig:real_world}(a) without any policy adaptation beyond training in Isaac Sim, using 30\,Hz live human RC joystick commands.
\paragraph{Experimental Setup.}
We focus on planar flight validation, zeroing the vertical components of both pilot and assisted commands so the low-level controller maintains a fixed altitude. Given the payload constraints of the lightweight quadrotor, a motion-capture system converts tracked poses into the LiDAR-equivalent observations and odometry inputs required by SPARE, without exposing obstacle coordinates or a global structured map. 
Flights are conducted in a \(6\,\mathrm{m}\times5\,\mathrm{m}\) indoor area using two complementary scenarios. The first places a central obstacle directly along the requested motion to test whether SPARE can produce a local detour and then return toward the commanded direction. The second combines three successive changes in command direction with several densely arranged obstacle regions. Separate Direct Execution flights provide qualitative references.
\paragraph{Results and Analysis.}
SPARE completes both scenarios, whereas the Direct Execution reference flights collide. In the first scenario, SPARE departs from the collision course, passes around the central obstacle, and converges back toward the requested motion. In the second, the executed trajectory realizes all three marked command changes and passes through a narrow gap between two obstacles while remaining responsive to the final command issued under visual occlusion. Figure~\ref{fig:real_world} associates these maneuvers with the corresponding command corrections and shows that obstacle clearance recovers after each closest approach, confirming direct control transfer under live human inputs.

\section{Conclusion}

We presented SPARE, a safety-aware shared control method that learns
residual corrections for pilot velocity commands from local sensing
without a predefined global goal or route. Its central principle is to regulate
intervention by the risk of directly executing the pilot command, preserving
locally feasible commands while retaining authority for decisive corrections in
clutter. Simulation experiments, ablations, and an interactive human user study support the effectiveness of the residual formulation and risk-aware reinforcement learning design. Physical flights further demonstrate direct control transfer under live human inputs and LiDAR-equivalent perception without fine-tuning.
Future work will integrate onboard LiDAR perception and extend this approach to more diverse user behaviors and dynamic environments. More broadly, the risk-conditioned residual assistance framework can be adapted beyond aerial robots to other shared control systems.

\section*{Acknowledgments}
This work was supported by Shanghai Artificial Intelligence Laboratory, the National Natural Science Foundation of China (No.~62622613), and the Natural Science Basic Research Program of Shaanxi (Nos.~2026JC-YXQN-220 and 2025JC-TBZC-07).

\bibliography{references}

@article{liu2025slope,
  title={Slope inspection under dense vegetation using LiDAR-based quadrotors},
  author={Liu, Wenyi and Ren, Yunfan and Guo, Rui and Kong, Vickie WW and Hung, Anthony SP and Zhu, Fangcheng and Cai, Yixi and Wu, Huajie and Zou, Yuying and Zhang, Fu},
  journal={Nature Communications},
  volume={16},
  number={1},
  pages={7411},
  year={2025},
  publisher={Nature Publishing Group UK London}
}

@article{abbink2018topology,
  author={Abbink, David A. and Carlson, Tom and Mulder, Mark and de Winter, Joost C. F. and Aminravan, Farzad and Gibo, Tricia L. and Boer, Erwin R.},
  journal={IEEE Transactions on Human-Machine Systems}, 
  title={A Topology of Shared Control Systems—Finding Common Ground in Diversity}, 
  year={2018},
  volume={48},
  number={5},
  pages={509-525},
  doi={10.1109/THMS.2018.2791570}
}

@article{marcano2020review,
  author={Marcano, Mauricio and Díaz, Sergio and Pérez, Joshué and Irigoyen, Eloy},
  journal={IEEE Transactions on Human-Machine Systems}, 
  title={A Review of Shared Control for Automated Vehicles: Theory and Applications}, 
  year={2020},
  volume={50},
  number={6},
  pages={475-491},
  doi={10.1109/THMS.2020.3017748}
}

@article{wang2026human,
  title={A Human-Oriented Cooperative Driving Approach: Integrating Driving Intention, State, and Conflict},
  author={Wang, Qin and Pang, Shanmin and Fang, Jianwu and Dong, Shengye and Liu, Fuhao and Xue, Jianru and Lv, Chen},
  journal={IEEE Transactions on Intelligent Transportation Systems},
  year={2026},
  publisher={IEEE}
}

@inproceedings{wang2018driver,
  title={A driver-automation shared control for forward collision avoidance while automation failure},
  author={Wang, Zheng and Zheng, Rencheng and Kaizuka, Tsutomu and Nakano, Kimihiko},
  booktitle={2018 IEEE International Conference on Intelligence and Safety for Robotics (ISR)},
  pages={93--98},
  year={2018},
  organization={IEEE}
}

@article{li2020indirect,
  title={Indirect shared control for cooperative driving between driver and automation in steer-by-wire vehicles},
  author={Li, Renjie and Li, Yanan and Li, Shengbo Eben and Zhang, Chaofei and Burdet, Etienne and Cheng, Bo},
  journal={IEEE Transactions on Intelligent Transportation Systems},
  volume={22},
  number={12},
  pages={7826--7836},
  year={2020},
  publisher={IEEE}
}

@inproceedings{chaubey2025minimal,
  title={Minimal Intervention Shared Control with Guaranteed Safety under Non-Convex Constraints},
  author={Chaubey, Shivam and Verdoja, Francesco and Deka, Shankar and Kyrki, Ville},
  booktitle={2026 IEEE International Conference on Robotics \& Automation (ICRA)},
  year={2025},
  organization={IEEE}
}

@article{yow2023shared,
  title={Shared autonomy of a robotic manipulator for grasping under human intent uncertainty using pomdps},
  author={Yow, J-Anne and Garg, Neha Priyadarshini and Ang, Wei Tech},
  journal={IEEE Transactions on Robotics},
  volume={40},
  pages={332--350},
  year={2023},
  publisher={IEEE}
}

@article{rakita2019shared,
  title={Shared control--based bimanual robot manipulation},
  author={Rakita, Daniel and Mutlu, Bilge and Gleicher, Michael and Hiatt, Laura M},
  journal={Science Robotics},
  volume={4},
  number={30},
  pages={eaaw0955},
  year={2019},
  publisher={American Association for the Advancement of Science}
}

@article{dragan2013policy,
  title={A policy-blending formalism for shared control},
  author={Dragan, Anca D. and Srinivasa, Siddhartha S.},
  journal={The International Journal of Robotics Research},
  volume={32},
  number={7},
  pages={790--805},
  year={2013},
  doi={10.1177/0278364913490324}
}

@article{javdani2018shared,
  title = {Shared Autonomy via Hindsight Optimization for Teleoperation and Teaming},
  author = {Javdani, Shervin and Srinivasa, Siddhartha S. and Bagnell, J. Andrew},
  journal = {The International Journal of Robotics Research},
  volume = {37},
  number = {7},
  pages = {717--742},
  year = {2018},
  doi = {10.1177/0278364918776060}
}

@article{tan2025optimal,
  title={Data-driven optimal shared control of unmanned aerial vehicles},
  author={Tan, Junkai and Xue, Shuangsi and Guo, Zihang and Li, Huan and Cao, Hui and Chen, Badong},
  journal={Neurocomputing},
  volume={622},
  pages={129428},
  year={2025},
  publisher={Elsevier}
}

@inproceedings{schaff2020residual,
  title = {Residual Policy Learning for Shared Autonomy},
  author = {Schaff, Charles and Walter, Matthew R.},
  booktitle = {Proceedings of Robotics: Science and Systems XVI},
  year = {2020},
  doi = {10.15607/RSS.2020.XVI.072}
}

@article{backman2025novice,
  title = {From Novice to Skilled: RL-Based Shared Autonomy Communicating with Pilots in UAV Multi-Task Missions},
  author = {Backman, Kal and Kuli{\'c}, Dana and Chung, Hoam},
  journal = {ACM Journal on Human-Robot Interaction},
  volume = {14},
  number = {2},
  pages = {37:1--37:37},
  year = {2025},
  doi = {10.1145/3712712}
}

@article{backman2023landing,
  title = {Reinforcement Learning for Shared Autonomy Drone Landings},
  author = {Backman, Kal and Kuli{\'c}, Dana and Chung, Hoam},
  journal = {Autonomous Robots},
  volume = {47},
  number = {8},
  pages = {1419--1438},
  year = {2023},
  doi = {10.1007/s10514-023-10143-3}
}

@inproceedings{johannink2019residual,
  title = {Residual Reinforcement Learning for Robot Control},
  author = {Johannink, Tobias and Bahl, Shikhar and Nair, Ashvin and Luo, Jianlan and Kumar, Avinash and Loskyll, Matthias and Ojea, Juan Aparicio and Solowjow, Eugen and Levine, Sergey},
  booktitle = {2019 International Conference on Robotics and Automation (ICRA)},
  pages = {6023--6029},
  year = {2019},
  doi = {10.1109/ICRA.2019.8794127}
}

@article{yousefi2025shared,
  title = {Shared Autonomy Policy Fine-Tuning and Alignment for Robotic Tasks},
  author = {Yousefi, Ehsan and Chen, Mo and Sharf, Inna},
  journal = {The International Journal of Robotics Research},
  volume = {44},
  number = {9},
  pages = {1443--1460},
  year = {2025},
  doi = {10.1177/02783649241312699}
}

@article{reddy2018shared,
  title = {Shared Autonomy via Deep Reinforcement Learning},
  author = {Reddy, Siddharth and Dragan, Anca D. and Levine, Sergey},
  journal = {arXiv preprint arXiv:1802.01744},
  year = {2018},
  doi = {10.48550/arXiv.1802.01744}
}

@inproceedings{zhang2025proxfly,
  title={Proxfly: Robust control for close proximity quadcopter flight via residual reinforcement learning},
  author={Zhang, Ruiqi and Zhang, Dingqi and Mueller, Mark W},
  booktitle={2025 IEEE International Conference on Robotics and Automation (ICRA)},
  pages={13683--13689},
  year={2025},
  organization={IEEE}
}

@inproceedings{wang2020integrated,
  title = {An Integrated Teleoperation Assistance System for Collision Avoidance of High-Speed UAVs in Complex Environments},
  author = {Wang, Min and Voos, Holger},
  booktitle = {2020 17th International Conference on Ubiquitous Robots (UR)},
  pages = {290--296},
  year = {2020},
  doi = {10.1109/UR49135.2020.9144902}
}

@article{zhang2020haptic,
  title={Haptic teleoperation of uavs through control barrier functions},
  author={Zhang, Dawei and Yang, Guang and Khurshid, Rebecca P},
  journal={IEEE transactions on haptics},
  volume={13},
  number={1},
  pages={109--115},
  year={2020},
  publisher={IEEE}
}

@article{shi2024human,
  title={Human-guided motion planner with perception awareness for assistive aerial teleoperation},
  author={Shi, Hang and Luo, Lingkun and Gao, Shiqi and Yu, Qiuyu and Hu, Shiqiang},
  journal={Advanced Robotics},
  volume={38},
  number={3},
  pages={152--167},
  year={2024},
  publisher={Taylor \& Francis}
}

@article{zhang2025haptic,
  title = {Safe and Stable Teleoperation of Quadrotor UAVs under Haptic Shared Autonomy},
  author = {Zhang, Dawei and Tron, Roberto},
  journal = {Autonomous Robots},
  volume = {49},
  number = {1},
  year = {2025},
  doi = {10.1007/s10514-024-10186-0}
}

@inproceedings{liu2023safe,
  title = {Safe Bilateral Teleoperation for a {UAV} Using Control Barrier Functions and Passivity},
  author = {Liu, Kai-Yuan and Ibuki, Tatsuya and Liu, Yen-Chen},
  booktitle = {2023 {IEEE} International Conference on Systems, Man, and Cybernetics ({SMC})},
  pages = {1494--1499},
  year = {2023},
  doi = {10.1109/SMC53992.2023.10394030}
}

@inproceedings{xu2018safe,
  title={Safe teleoperation of dynamic uavs through control barrier functions},
  author={Xu, Bin and Sreenath, Koushil},
  booktitle={2018 IEEE International Conference on Robotics and Automation (ICRA)},
  pages={7848--7855},
  year={2018},
  organization={IEEE}
}

@inproceedings{ross2013learning,
  title={Learning Monocular Reactive UAV Control in Cluttered Natural Environments},
  author={Ross, Stephane and Melik-Barkhudarov, Narek and Shankar, Kumar Shaurya and Wendel, Andreas and Dey, Debadeepta and Bagnell, J. Andrew and Hebert, Martial},
  booktitle={2013 IEEE International Conference on Robotics and Automation (ICRA)},
  pages={1765--1772},
  year={2013},
  doi={10.1109/ICRA.2013.6630809}
}

@article{loquercio2018dronet,
  title={{DroNet}: Learning to Fly by Driving},
  author={Loquercio, Antonio and Maqueda, Ana I. and del-Blanco, Carlos R. and Scaramuzza, Davide},
  journal={IEEE Robotics and Automation Letters},
  volume={3},
  number={2},
  pages={1088--1095},
  year={2018},
  doi={10.1109/LRA.2018.2795643}
}

@article{loquercio2021highspeed,
  title = {Learning High-Speed Flight in the Wild},
  author = {Loquercio, Antonio and Kaufmann, Elia and Ranftl, Rene and Dosovitskiy, Alexey and Koltun, Vladlen and Scaramuzza, Davide},
  journal = {Science Robotics},
  volume = {6},
  number = {59},
  pages = {eabg5810},
  year = {2021},
  doi = {10.1126/scirobotics.abg5810}
}

@article{xu2025navrl,
  title = {NavRL: Learning Safe Flight in Dynamic Environments},
  author = {Xu, Zhefan and Han, Xinming and Shen, Haoyu and Jin, Hanyu and Shimada, Kenji},
  journal = {IEEE Robotics and Automation Letters},
  volume = {10},
  number = {4},
  pages = {3668--3675},
  year = {2025},
  doi = {10.1109/LRA.2025.3546069}
}

@inproceedings{sadeghi2017cad2rl,
  title = {{CAD2RL}: Real Single-Image Flight without a Single Real Image},
  author = {Sadeghi, Fereshteh and Levine, Sergey},
  booktitle = {Robotics: Science and Systems},
  year = {2017}
}

@article{rubi2021quadrotor,
  title = {Quadrotor Path Following and Reactive Obstacle Avoidance with Deep Reinforcement Learning},
  author = {Rubi, Bartomeu and Morcego, Bernardo and Perez, Ramon},
  journal = {Journal of Intelligent \& Robotic Systems},
  volume = {103},
  number = {4},
  year = {2021},
  doi = {10.1007/s10846-021-01491-2}
}

@article{xiao2025time,
  title = {Time-Optimal Flight in Cluttered Environments via Safe Reinforcement Learning},
  author = {Xiao, Wei and Feng, Zhaohan and Zhou, Ziyu and Sun, Jian and Wang, Gang and Chen, Jie},
  journal = {Unmanned Systems},
  volume = {14},
  number = {2},
  pages = {391--400},
  year = {2025},
  doi = {10.1142/S230138502650007X}
}

@article{gao2025openfly,
  title={OpenFly: A comprehensive platform for aerial vision-language navigation},
  author={Gao, Yunpeng and Li, Chenhui and You, Zhongrui and Liu, Junli and Li, Zhen and Chen, Pengan and Chen, Qizhi and Tang, Zhonghan and Wang, Liansheng and Yang, Penghui and others},
  journal={arXiv preprint arXiv:2502.18041},
  year={2025}
}

@inproceedings{brilli2023monocular,
  title={Monocular reactive collision avoidance for mav teleoperation with deep reinforcement learning},
  author={Brilli, Raffaele and Legittimo, Marco and Crocetti, Francesco and Leomanni, Mirko and Fravolini, Mario Luca and Costante, Gabriele},
  booktitle={2023 IEEE International Conference on Robotics and Automation (ICRA)},
  pages={12535--12541},
  year={2023},
  organization={IEEE}
}

@article{wen2025sacrrl,
  title={A deep residual reinforcement learning algorithm based on Soft Actor-Critic for autonomous navigation},
  author={Wen, Shuhuan and Shu, Yili and Rad, Ahmad and Wen, Zeteng and Guo, Zhengzheng and Gong, Simeng},
  journal={Expert Systems with Applications},
  volume={259},
  pages={125238},
  year={2025},
  publisher={Elsevier}
}

@article{zhou2021egoplanner,
  title = {EGO-Planner: An ESDF-Free Gradient-Based Local Planner for Quadrotors},
  author = {Zhou, Xin and Wang, Zhepei and Ye, Hongkai and Xu, Chao and Gao, Fei},
  journal = {IEEE Robotics and Automation Letters},
  volume = {6},
  number = {2},
  pages = {478--485},
  year = {2021},
  doi = {10.1109/LRA.2020.3047728}
}

@article{tordesillas2022faster,
  title = {{FASTER}: Fast and Safe Trajectory Planner for Navigation in Unknown Environments},
  author = {Tordesillas, Jesus and Lopez, Brett T. and Everett, Michael and How, Jonathan P.},
  journal = {IEEE Transactions on Robotics},
  volume = {38},
  number = {2},
  pages = {922--938},
  year = {2022},
  doi = {10.1109/TRO.2021.3100142}
}

@article{liu2017planning,
  title={Planning Dynamically Feasible Trajectories for Quadrotors Using Safe Flight Corridors in 3-D Complex Environments},
  author={Liu, Sikang and Watterson, Michael and Mohta, Kartik and Sun, Ke and Bhattacharya, Subhrajit and Taylor, Camillo J. and Kumar, Vijay},
  journal={IEEE Robotics and Automation Letters},
  volume={2},
  number={3},
  pages={1688--1695},
  year={2017},
  doi={10.1109/LRA.2017.2663526}
}

@article{gao2019flying,
  title={Flying on Point Clouds: Online Trajectory Generation and Autonomous Navigation for Quadrotors in Cluttered Environments},
  author={Gao, Fei and Wu, William and Gao, Wei and Shen, Shaojie},
  journal={Journal of Field Robotics},
  volume={36},
  pages={710--733},
  year={2019},
  doi={10.1002/rob.21842}
}

@article{ding2019efficient,
  title={An Efficient B-Spline-Based Kinodynamic Replanning Framework for Quadrotors},
  author={Ding, Wenchao and Gao, Wenliang and Wang, Kaixuan and Shen, Shaojie},
  journal={IEEE Transactions on Robotics},
  volume={35},
  number={6},
  pages={1287--1306},
  year={2019},
  doi={10.1109/TRO.2019.2926390}
}

@article{schulman2017ppo,
  title = {Proximal Policy Optimization Algorithms},
  author = {Schulman, John and Wolski, Filip and Dhariwal, Prafulla and Radford, Alec and Klimov, Oleg},
  journal = {arXiv preprint arXiv:1707.06347},
  year = {2017},
  doi = {10.48550/arXiv.1707.06347}
}

@InProceedings{chou2017beta,
  title = 	 {Improving Stochastic Policy Gradients in Continuous Control with Deep Reinforcement Learning using the Beta Distribution},
  author =       {Po-Wei Chou and Daniel Maturana and Sebastian Scherer},
  booktitle = 	 {Proceedings of the 34th International Conference on Machine Learning},
  pages = 	 {834--843},
  year = 	 {2017},
  editor = 	 {Precup, Doina and Teh, Yee Whye},
  volume = 	 {70},
  series = 	 {Proceedings of Machine Learning Research},
  month = 	 {06--11 Aug},
  publisher =    {PMLR},
  url = 	 {https://proceedings.mlr.press/v70/chou17a.html}
}

@article{lagae2010procnoise,
  title={A survey of procedural noise functions},
  author={Lagae, Ares and Lefebvre, Sylvain and Cook, Rob and DeRose, Tony and Drettakis, George and Ebert, David S and Lewis, John P and Perlin, Ken and Zwicker, Matthias},
  journal={Computer Graphics Forum},
  volume={29},
  number={8},
  pages={2579--2600},
  year={2010},
  publisher={Wiley Online Library}
}

@article{xu2024omnidrones,
  author={Xu, Botian and Gao, Feng and Yu, Chao and Zhang, Ruize and Wu, Yi and Wang, Yu},
  journal={IEEE Robotics and Automation Letters}, 
  title={OmniDrones: An Efficient and Flexible Platform for Reinforcement Learning in Drone Control}, 
  year={2024},
  volume={9},
  number={3},
  pages={2838-2844},
  doi={10.1109/LRA.2024.3356168}
}

@article{guo2026hugebench,
  title={HUGE-Bench: A Benchmark for High-Level UAV Vision-Language-Action Tasks},
  author={Guo, Jingyu and Chen, Ziye and Li, Ziwen and Gao, Zhengqing and Huang, Jiaxin and Zhang, Hanlue and Huang, Fengming and Yao, Yu and Liu, Tongliang and Gong, Mingming},
  journal={arXiv preprint arXiv:2603.19822},
  year={2026}
}

@article{liu2026dripc,
  title={{DR-IPC}: Disturbance-Resilient Integrated Planning and Control for {LiDAR}-Based Quadrotor Navigation},
  author={Liu, Peng and Wang, Jingyan and Ye, Qipeng and Li, Wen and Su, Jinya and Wang, Zuo and Li, Shihua and Yan, Yunda},
  journal={arXiv preprint arXiv:2610.03530},
  year={2026}
}

@inproceedings{quan2021evaplanner,
  title={{EVA-Planner}: Environmental Adaptive Quadrotor Planning},
  author={Quan, Lun and Zhang, Zhiwei and Zhong, Xingguang and Xu, Chao and Gao, Fei},
  booktitle={2021 IEEE International Conference on Robotics and Automation (ICRA)},
  pages={398--404},
  year={2021},
  organization={IEEE}
}

@article{chen2023ras,
  title={Risk-Aware Trajectory Sampling for Quadrotor Obstacle Avoidance in Dynamic Environments},
  author={Chen, Gang and Peng, Peng and Zhang, Peihan and Dong, Wei},
  journal={IEEE Transactions on Industrial Electronics},
  volume={70},
  number={12},
  pages={12606--12615},
  year={2023},
  publisher={IEEE}
}

@inproceedings{mcmahan2024ida,
  title={Shared Autonomy with {IDA}: Interventional Diffusion Assistance},
  author={McMahan, Brandon J. and Peng, Zhenghao and Zhou, Bolei and Kao, Jonathan C.},
  booktitle={Advances in Neural Information Processing Systems (NeurIPS)},
  volume={37},
  pages={128330--128354},
  year={2024}
}

@inproceedings{sun2025flashback,
  title={{FlashBack}: Consistency Model-Accelerated Shared Autonomy},
  author={Sun, L. and Ji, J. and Tan, X. and Walter, Matthew R.},
  booktitle={Conference on Robot Learning (CoRL)},
  pages={924--940},
  year={2025}
}

\clearpage
\appendix

\section{Complete Policy Parameterization}
\label{sec:app_policy}

\subsection{Observation and action conventions}
\label{sec:app_observation}

The policy observation is
\(o_t=(l_t,s_t,u_t)\). The light detection and ranging (LiDAR) tensor
\(l_t\in\R^{1\times36\times4}\) contains 36 horizontal directions at
\(10^\circ\) resolution and four vertical directions spanning
\([-10^\circ,20^\circ]\). A return at distance \(r\) is represented as
\((r_{\max}-r)/r_{\max}\), where \(r_{\max}=4\,\mathrm{m}\); hence a larger
value denotes a closer surface. The proprioceptive vector
\(s_t\in\R^{10}\) concatenates body-frame linear velocity, body-frame angular
velocity, and the attitude quaternion. The pilot command
\(u_t\in\R^3\) is a body-frame velocity command. Neither the actor nor critic
receives a global goal, obstacle coordinates, or a map.

The normalization and affine decoding referenced in
Sec.~\ref{sec:residual_policy} operate componentwise:
\begin{equation}
\begin{aligned}
 \mathcal N(x)&=
 \clip\!\left(\frac{x/v_{\max}+\mathbf 1}{2},\epsilon,1-\epsilon\right),\\
 \mathcal N^{-1}(\bar x)&=v_{\max}(2\bar x-\mathbf 1),
\end{aligned}
 \label{eq:app_normalization}
\end{equation}
Here, \(\clip(x,\ell,h)\) limits every component of \(x\) to
\([\ell,h]\); all later clipping is likewise componentwise unless otherwise
stated. The sampled physical action is converted from the body frame to the
world frame using the current yaw before it is passed to the velocity controller.

\subsection{Residual Beta distribution}
\label{sec:app_beta}

The actor emits six scalars: three residual coordinates
\(\Delta_\theta(o_t)\) and three unconstrained concentration logits
\(\zeta_\theta(o_t)\). The modal location \(m_t\), concentration scale \(c_t\),
and independent Beta parameters are
\begin{align}
 m_t &=
 \clip\!\left(\mathcal N(u_t)+\Delta_\theta(o_t),
              \epsilon,1-\epsilon\right), \label{eq:app_beta_mode}\\
 c_t &= c_{\min}+
 \clip\!\left(\softplus(\zeta_\theta(o_t)),0,c_{\mathrm{cap}}\right),
 \label{eq:app_beta_conc}\\
\alpha_t&=m_t\odot c_t+\mathbf 1,\qquad
\beta_t=(\mathbf 1-m_t)\odot c_t+\mathbf 1. \label{eq:app_beta_params}
\end{align}
Here, \(\softplus(x)=\log(1+e^x)\), \(\odot\) denotes elementwise
multiplication, and \(\mathbf 1\) is an all-ones vector. The
\(+\mathbf 1\) offsets ensure
\(\alpha_t,\beta_t>1\). Consequently, the
mode of every component is exactly
\((\alpha_t-1)/(\alpha_t+\beta_t-2)=m_t\), including at initialization.
The statistical Beta concentration is
\(\alpha_t+\beta_t=c_t+2\); the distinction is due to the two unit offsets.
Training samples \(\bar a_t\) from the resulting factorized Beta distribution
and uses \(a_t=\mathcal N^{-1}(\bar a_t)\). Evaluation uses the deterministic
mode \(\hat a_t=\mathcal N^{-1}(m_t)\).

The policy and initialization constants are collected in
Table~\ref{tab:policy_params}. With the small final-layer initialization, the
initial residual is approximately zero; hence the initial deterministic command
from SPARE is approximately
the pilot command.

\begin{table}[t]
 \centering
 \small
 \setlength{\tabcolsep}{3.2pt}
 \caption{Policy-distribution and initialization parameters.}
 \label{tab:policy_params}
 \begin{tabular}{@{}lll@{}}
 \toprule
 Symbol & Meaning & Value\\
 \midrule
 \(v_{\max}\) & Simulation action limit & \(2.0\,\mathrm{m/s}\)\\
 \(\epsilon\) & Beta-boundary margin & \(0.01\)\\
 \(c_{\min}\) & Minimum concentration scale & \(2\)\\
 \(c_{\mathrm{cap}}\) & Softplus-increment cap & \(100\)\\
 \(g_{\mathrm{init}}\) & Orthogonal linear-layer gain & \(\sqrt 2\)\\
 \(w_{\mathrm{out},0}\) & Final actor weight value & \(10^{-6}\)\\
 \(b_{\mathrm{out},0}\) & Final actor bias value & \(0\)\\
 \bottomrule
 \end{tabular}
\end{table}

\section{Paired Risk Estimator}
\label{sec:app_risk}

\subsection{Directional command risk}
\label{sec:app_command_risk}

This section specifies the local LiDAR estimator used for the results in the
main paper and summarized in Sec.~\ref{sec:dynamic_risk}.

Let \(q\in\R^3\) be a candidate world-frame velocity, and retain the
main-paper notation \(r_{t,j}\) and \(e_{t,j}\) for the range and unit
direction of ray \(j\). Define
\begin{align}
 s(q)&=\|q\|_2,\qquad
 \widetilde q=\frac{q}{\max\{s(q),\varepsilon_c\}},\notag\\
 \cos\theta_{t,j}(q)&=
 e_{t,j}^{\top}\widetilde q,\qquad
 \nu_{t,j}(q)=s(q)\cos\theta_{t,j}(q),
 \label{eq:app_ray_geometry}\\
 \mathcal C_t(q)&=
 \left\{j\ \middle|\
 \begin{aligned}
 r_{t,j}&<r_{\max}-\varepsilon_{\mathrm{hit}},\\[-1mm]
 \cos\theta_{t,j}(q)&\geq\cos\phi,\\[-1mm]
 \nu_{t,j}(q)&\geq v_{\mathrm{close}}
 \end{aligned}
 \right\}. \label{eq:app_valid_ray}
\end{align}
Because directional risk is active only when
\(s(q)>v_{\min}>\varepsilon_c\), its projected closing speed satisfies
\(\nu_{t,j}(q)=q^\top e_{t,j}\), matching the quantity used in
Sec.~\ref{sec:dynamic_risk}; the stabilized form above also specifies the
implementation's near-zero handling.
The smooth mappings and alignment weight are
\begin{align}
 R_d(r)&=\sigmoid\!\left(\frac{d_{\mathrm{safe}}-r}{T_d}\right),
 \label{eq:app_distance_risk}\\
 \tau_{t,j}(q)&=\frac{[r_{t,j}-d_{\mathrm{safe}}]_+}
 {\max\{\nu_{t,j}(q),\varepsilon_c\}},\label{eq:app_ttc}\\
 R_\tau(\tau)&=\sigmoid\!\left(\frac{\tau_{\mathrm{safe}}-\tau}{T_\tau}\right),
 \label{eq:app_ttc_risk}\\
\omega_{t,j}(q)&=
 \clip\!\left(
 \frac{\cos\theta_{t,j}(q)-\cos\phi}
 {\max\{1-\cos\phi,\varepsilon_\omega\}},0,1
\right)^\kappa. \label{eq:app_angle_weight}
\end{align}
Here, \(\sigmoid(x)=(1+e^{-x})^{-1}\), and \([x]_+\) denotes
\(\max\{x,0\}\). The variable \(\tau_{t,j}\) is the time to contact (TTC)
with the desired-clearance boundary.
Define
\(\xi_{t,j}(q)=\omega_{t,j}(q)
\max\{R_d(r_{t,j}),R_\tau(\tau_{t,j}(q))\}\).
The command risk is
\begin{equation}
 \rho_t(q)=
 \begin{cases}
 \displaystyle\max_{j\in\mathcal C_t(q)}\xi_{t,j}(q),
 &s(q)>v_{\min},\ \mathcal C_t(q)\neq\varnothing,\\[1mm]
 0,&\text{otherwise},
 \end{cases}
 \label{eq:app_directional_risk}
\end{equation}
where \(\mathcal C_t(q)\) is the set satisfying
Eq.~\eqref{eq:app_valid_ray}. In particular, a near-zero command or an empty
cone has zero directional risk; it does not create a numerical maximum over an
empty tensor.

\subsection{Proximity, delay, and full risk}
\label{sec:app_delay_risk}

The proximity term accounts for the nearest return even if it lies outside a
candidate command cone. Let
\(j_t^\star=\arg\min_j r_{t,j}\),
\(r_t^\star=r_{t,j_t^\star}\), and
\(\nu_t^\star=v_t^\top e_{t,j_t^\star}\). The clearance component in the main
paper is equivalently
\begin{equation}
 R_{\mathrm{clear},t}=R_d(r_t^\star)
 =\max_j R_d(r_{t,j}).
 \label{eq:app_clearance_risk}
\end{equation}
To capture lateral near-contact motion, the implementation augments the
clearance component with a motion-gated term for the nearest ray:
\begin{align}
 \tau_t^\star&=\frac{[r_t^\star-d_{\mathrm{safe}}]_+}
 {\max\{\nu_t^\star,\varepsilon_c\}},\label{eq:app_side_ttc}\\
 \widetilde R_{\mathrm{side},t}={}&
 \sigmoid\!\left(\frac{\tau_{\mathrm{side}}-\tau_t^\star}
 {T_{\tau,\mathrm{side}}}\right)\nonumber\\
 &{}\times
 \sigmoid\!\left(\frac{d_{\mathrm{side}}-r_t^\star}
 {T_{d,\mathrm{side}}}\right)\nonumber\\
 &{}\times
 \sigmoid\!\left(
 \frac{\nu_t^\star-v_{\mathrm{close}}}{T_{\mathrm{close}}}\right),
 \label{eq:app_side_risk}\\
 R_{\mathrm{side},t}&=
 \begin{cases}
 \widetilde R_{\mathrm{side},t},&
 \nu_t^\star\geq v_{\mathrm{close}},\\
 0,&\text{otherwise}.
 \end{cases}\label{eq:app_side_gate}
\end{align}
The complete proximity, delay, and full-risk terms are
\begin{align}
 \rho_{\mathrm{prox},t}&=
 \max\{R_{\mathrm{clear},t},R_{\mathrm{side},t}\},\\
 \rho_{\mathrm{vel},t}&=\rho_t(v_t),\\
 \rho_{\mathrm{delay},t}&=
 \max\{\rho_{\mathrm{prox},t},\rho_{\mathrm{vel},t}\},\\
 \rho_t^{\mathrm{full}}(q)&=
 \max\{\rho_t(q),\rho_{\mathrm{delay},t}\}.
\end{align}
The same issue-time LiDAR scan and state are used for \(u_t\) and \(a_t\), so
the shared delay term cannot favor either candidate. Table~\ref{tab:risk_params}
lists every active risk parameter.

\begin{table}[t]
 \centering
 \small
 \setlength{\tabcolsep}{3.5pt}
 \caption{Parameters of the paired LiDAR risk estimator.}
 \label{tab:risk_params}
 \begin{tabular}{@{}ll@{}}
 \toprule
 Quantity & Value\\
 \midrule
 LiDAR range \(r_{\max}\) & \(4.0\,\mathrm{m}\)\\
 Desired clearance \(d_{\mathrm{safe}}\) & \(0.5\,\mathrm{m}\)\\
 Distance temperature \(T_d\) & \(0.10\,\mathrm{m}\)\\
 Cone half-angle \(\phi\) & \(25^\circ\)\\
 Angular exponent \(\kappa\) & \(2\)\\
 TTC threshold \(\tau_{\mathrm{safe}}\) & \(1.0\,\mathrm{s}\)\\
 TTC temperature \(T_\tau\) & \(0.25\,\mathrm{s}\)\\
 Minimum active speed \(v_{\min}\) & \(0.10\,\mathrm{m/s}\)\\
 Minimum closing speed \(v_{\mathrm{close}}\) & \(0.15\,\mathrm{m/s}\)\\
 Numerical speed floor \(\varepsilon_c\) & \(10^{-6}\,\mathrm{m/s}\)\\
 Angular denominator floor \(\varepsilon_\omega\) & \(10^{-6}\)\\
 Closing-speed temperature \(T_{\mathrm{close}}\) & \(0.08\,\mathrm{m/s}\)\\
 Side-distance trigger \(d_{\mathrm{side}}\) & \(1.0\,\mathrm{m}\)\\
 Side-distance temperature \(T_{d,\mathrm{side}}\) & \(0.20\,\mathrm{m}\)\\
 Side TTC threshold \(\tau_{\mathrm{side}}\) & \(0.8\,\mathrm{s}\)\\
 Side TTC temperature \(T_{\tau,\mathrm{side}}\) & \(0.30\,\mathrm{s}\)\\
 Valid-hit margin \(\varepsilon_{\mathrm{hit}}\) & \(0.02\,\mathrm{m}\)\\
 \bottomrule
 \end{tabular}
\end{table}

\section{Complete Training Objective}
\label{sec:app_objective}

\subsection{Rollout reward}
\label{sec:app_reward}

Let \(u_t^w\) be the pilot command rotated into the world frame using the yaw
at command issue time, and let \(v_t^w\) be the realized world-frame velocity.
For \(p,q\in\R^3\), define the stabilized cosine
\begin{equation}
 \cos_{\varepsilon_{\cos}}(p,q)=
 \frac{p^\top q}
 {\max\{\|p\|_2,\varepsilon_{\cos}\}
  \max\{\|q\|_2,\varepsilon_{\cos}\}}.
 \label{eq:app_stable_cosine}
\end{equation}
The task term referenced in Sec.~\ref{sec:reward} is
\begin{equation}
\begin{aligned}
 r_{\mathrm{task},t}
 ={}&w_{\mathrm{mag}}
 \exp\!\left(-\eta_v\|u_t^w-v_t^w\|_2\right)\\
 &+w_{\mathrm{dir}}
 \frac{1+\cos_{\varepsilon_{\cos}}(u_t^w,v_t^w)}{2},
\end{aligned}
 \label{eq:app_task_reward}
\end{equation}
The following-reward gate is
\begin{equation}
 g_f(\rho)=\clip(1-\alpha_f\rho,g_{\min},1).
 \label{eq:app_follow_gate}
\end{equation}

Let \(\delta_h\) be the tolerance outside the nominal flight-height interval.
The height cost is
\begin{equation}
\begin{aligned}
 c_h(z)={}&
 [z-(h_{\max}+\delta_h)]_+^2\\
 &{}+
 [(h_{\min}-\delta_h)-z]_+^2.
\end{aligned}
 \label{eq:app_height}
\end{equation}
The complete auxiliary term is
\begin{align}
 r_{\mathrm{aux},t}={}&
 w_{\mathrm{surv}}
 -w_{\mathrm{sm}}
 \left(\frac{\|a_t-a_{t-1}\|_2}{v_{\max}}\right)^2\notag\\
 &{}-w_h\,c_h(z_t)
 -c_{\mathrm{crash}}\mathbf{1}_{\mathrm{crash},t}.
 \label{eq:app_aux}
\end{align}
Here, \(\mathbf{1}_{\mathrm{crash},t}\) indicates a collision or out-of-bounds
termination rather than a timeout.

Combining these definitions gives the rollout reward in exactly the notation
of Eq.~\eqref{eq:tf_reward}:
\begin{align}
 r_t={}&
 g_f(\rho_t^u)r_{\mathrm{task},t}
 -w_{\mathrm{rel}}[\rho_t^a-\rho_t^u]_+
 -w_{\mathrm{abs}}\rho_t^{a,\mathrm{full}}\nonumber\\
 &-w_{\mathrm{delay}}\rho_{\mathrm{delay},t}
 +r_{\mathrm{aux},t}.
 \label{eq:app_full_reward}
\end{align}

\subsection{Risk-gated modal regularization}
\label{sec:app_regularization}

The deviation gate used in Eq.~\eqref{eq:ppo_reg_loss} is
\begin{equation}
 g_\Delta(\rho)=
 g_{\mathrm{danger}}+
 (g_{\mathrm{safe}}-g_{\mathrm{danger}})(1-\rho)^{p}.
 \label{eq:app_deviation_gate}
\end{equation}
The actor regularizer is evaluated on the detached pilot-command risk and on
the modal residual,
\[
 \mathcal L_{\Delta}
 =\lambda_\Delta
 \E_t\!\left[
 g_\Delta(\rho_t^u)D_t
 \right].
\]
It affects only the actor. The critic is optimized against returns from
Eq.~\eqref{eq:app_full_reward}.

\begin{table*}[t]
 \centering
 \small
 \setlength{\tabcolsep}{4.0pt}
 \caption{Active objective parameters used in the reported campaign. The stage
 schedule for \(\lambda_\Delta\) is given in
 Table~\ref{tab:curriculum}.}
 \label{tab:objective_params}
 \begin{tabular}{@{}llllll@{}}
 \toprule
 Symbol & Meaning & Value & Symbol & Meaning & Value\\
 \midrule
 \(w_{\mathrm{mag}}\) & Speed-matching weight & \(1.0\) &
 \(w_{\mathrm{dir}}\) & Direction-alignment weight & \(0.5\)\\
 \(\eta_v\) & Speed-error decay & \(2.0\,\mathrm{s/m}\) &
 \(\varepsilon_{\cos}\) & Cosine norm floor & \(10^{-8}\)\\
 \(\alpha_f\) & Following-gate slope & \(0.5\) &
 \(g_{\min}\) & Minimum following gate & \(0.35\)\\
 \(w_{\mathrm{rel}}\) & Relative-risk weight & \(1.5\) &
 \(w_{\mathrm{abs}}\) & Full-risk weight & \(0.4\)\\
 \(w_{\mathrm{delay}}\) & Delay-risk weight & \(0.3\) &
 \(w_{\mathrm{surv}}\) & Per-step survival reward & \(0.2\)\\
 \(w_{\mathrm{sm}}\) & Action-smoothness weight & \(0.5\) &
 \(w_h\) & Height-violation weight & \(10\)\\
 \(h_{\min},h_{\max}\) & Nominal height interval & \(2,8\,\mathrm{m}\) &
 \(\delta_h\) & Height tolerance & \(0.2\,\mathrm{m}\)\\
 \(c_{\mathrm{crash}}\) & Crash/out-of-bounds cost & \(10\) &
 \(g_{\mathrm{safe}}\) & Safe-command deviation gate & \(1.0\)\\
 \(g_{\mathrm{danger}}\) & Dangerous-command deviation gate & \(0.025\) &
 \(p\) & Deviation-gate exponent & \(1.5\)\\
 \bottomrule
 \end{tabular}
\end{table*}

\section{Network Architecture and Proximal Policy Optimization Details}
\label{sec:app_network_ppo}

\subsection{Network architecture}
\label{sec:app_network}

\begin{figure*}[t]
 \centering
 \includegraphics[width=\textwidth]{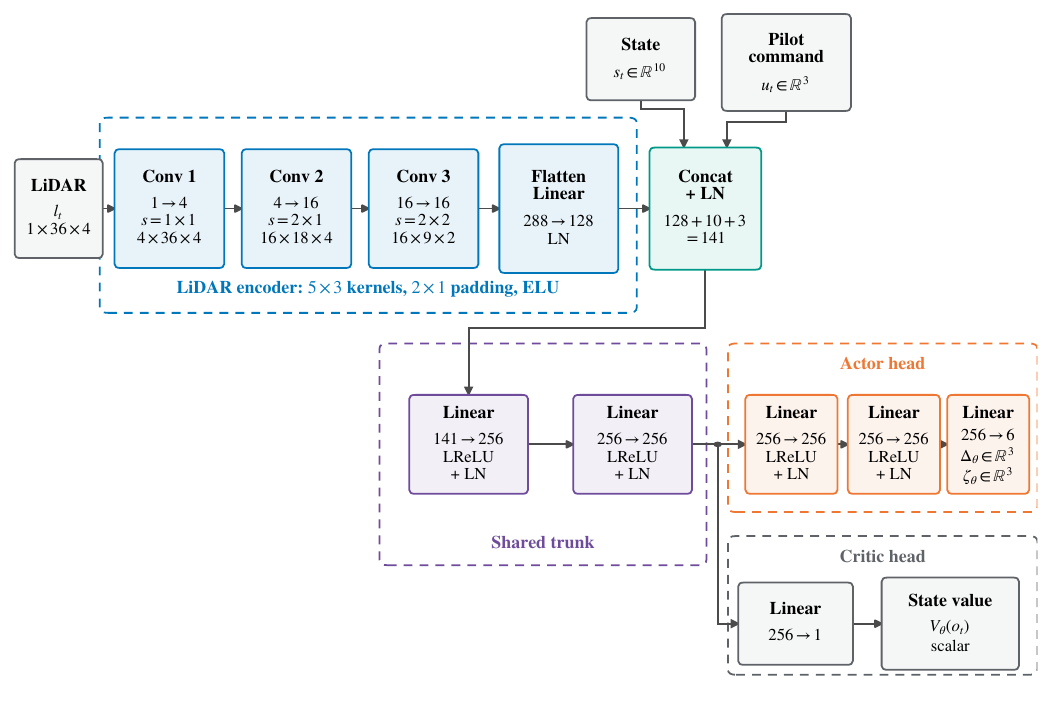}
 \caption{Feed-forward policy network used for SPARE and the navigation
 reinforcement-learning baseline NavRL\textsuperscript{\(\dagger\)}. The dagger
 marks the shared-control adaptation detailed in
 Sec.~\ref{sec:app_baselines}. ``Conv'' and ``Concat''
 denote convolution and concatenation; ``LN,'' ``LReLU,'' and ``ELU'' denote
 layer normalization, leaky rectified linear unit, and exponential linear unit.
 Tensor dimensions shown in the convolution blocks are
 channel\({\times}\)horizontal\({\times}\)vertical. The LiDAR
 encoder and shared trunk feed both heads; the actor emits three residual
 coordinates and three concentration logits, while the critic emits one state
 value.}
 \label{fig:network}
\end{figure*}

Figure~\ref{fig:network} gives the complete feed-forward architecture. The
LiDAR encoder produces 128 features. Concatenating these with the
10-dimensional state and 3-dimensional pilot command yields a
141-dimensional vector, which is normalized before the shared multilayer
perceptron (MLP). The actor and critic share the LiDAR encoder and the two-layer
256-dimensional trunk. The actor then uses a separate two-layer head and the
critic uses a single linear value head. Every layer-normalization operation
uses \(\epsilon_{\mathrm{LN}}=10^{-3}\), where LN denotes layer normalization,
and each leaky rectified linear unit uses slope 0.01.

\subsection{Optimization}
\label{sec:app_ppo}

For proximal policy optimization (PPO), we use generalized advantage estimation
(GAE) with
\(\gamma=0.99\) and \(\lambda_{\mathrm{GAE}}=0.95\), normalize advantages
within each update, and normalize value targets with an exponential running
statistic (decay \(0.995\), numerical constant \(10^{-5}\)). The actor and
critic clipping ratios are both 0.1. The critic uses the maximum of the
clipped and unclipped Huber losses with Huber transition \(\delta=10\).
Feature encoder, actor, and critic use separate Adam optimizers, each with
learning rate \(10^{-4}\), \(\beta=(0.9,0.999)\),
\(\epsilon_{\mathrm{Adam}}=10^{-8}\). Gradients of each
parameter group are clipped to norm 5. The critic coefficient is 1.0. Action
log probabilities and entropies are summed over the three coordinates; the
mean clipped surrogate is multiplied by the action dimension, three, before
the modal regularizer is added. For numerical stability, normalized samples
are clipped \(10^{-6}\) inside the action bounds for log-probability
evaluation, the log importance ratio is clipped to \([-20,20]\), and the
exponentiated ratio is capped at 10.

Each update uses 10 PPO epochs and 64 equal minibatches. At stages 1--2, the
rollout contains \(1024\times128=131{,}072\) samples and each minibatch contains
2,048 samples. At stage 3, it contains
\(1024\times256=262{,}144\) samples and each minibatch contains 4,096 samples.
The entropy coefficient and residual-regularization coefficient are the only
PPO loss coefficients changed across stages; their schedules are reported in
Table~\ref{tab:curriculum}.

\section{Training Environment and Curriculum}
\label{sec:app_curriculum}

\subsection{Isaac Sim environment}
\label{sec:app_training_env}

Training uses 1,024 parallel Isaac Sim environments and the Hummingbird
quadrotor model with a position controller. The physics step is
\(0.016\,\mathrm{s}\). Each tunnel occupies a
\(24\,\mathrm{m}\times12\,\mathrm{m}\) horizontal region and contains randomly
placed vertical obstacles. Obstacle width is sampled from
\([0.4,1.1]\,\mathrm{m}\) and height from \([8,20]\,\mathrm{m}\).
The quadrotor starts at \(x=-7\,\mathrm{m}\), \(z=5\,\mathrm{m}\), with
lateral position sampled from \([-4.8,4.8]\,\mathrm{m}\) and initial heading
along \(+x\).

An episode succeeds when \(x>10\,\mathrm{m}\), terminates on an obstacle
clearance below \(0.3\,\mathrm{m}\) or altitude outside
\([0.2,11]\,\mathrm{m}\), and is truncated after 1,500 physics steps
(\(24\,\mathrm{s}\)). These training-only reset conditions are not policy
inputs. In particular, the \(x\)-coordinate and terminal plane are not
observed by the network.

\subsection{Simulated pilot traces}
\label{sec:app_pilot}

Pilot inputs are generated offline in the body frame at the simulator time
step. The data contain 1,024 trajectories of 100,000 time steps each, with
three velocity coordinates and maximum speed \(2\,\mathrm{m/s}\). The
generator uses independent bounded Perlin-noise channels with a persistent
positive longitudinal bias. Across traces, the noise frequency spans
\([0.12,0.34]\), the smoothness parameter spans \([0.30,0.75]\), and the
laziness/deadband parameter spans \([0,0.20]\). Directional noise amplitudes
are \(0.18,0.65,0.30\) for the longitudinal, lateral, and vertical channels,
respectively, before enforcing the speed and workspace bounds.

The stored position references are bounded to
\(x\in[-8,12]\,\mathrm{m}\), \(y\in[-5,5]\,\mathrm{m}\), and
\(z\in[2.5,7.5]\,\mathrm{m}\). The reported campaign uses raw playback:
it samples a trace and temporal offset but does not rescale the trace according
to a particular obstacle realization. The command generator never queries
LiDAR, obstacle geometry, a collision checker, or an assistance policy.

\subsection{Three-stage schedule and training budget}
\label{sec:app_stage_schedule}

The final model is trained as one checkpoint-linked three-stage campaign with
seed 42. Each stage runs 2,010 PPO updates, numbered 0--2009, and the final
checkpoint of one stage initializes the next. Environment difficulty is
changed manually between stages.

\begin{table*}[t]
 \centering
 \small
 \setlength{\tabcolsep}{4.5pt}
 \caption{Complete curriculum and stage-dependent hyperparameters. All stages
 use 1,024 environments, 10 PPO epochs, 64 minibatches, learning rate
 \(10^{-4}\), and the distribution constants in
 Table~\ref{tab:policy_params}.}
 \label{tab:curriculum}
 \resizebox{\textwidth}{!}{%
 \begin{tabular}{@{}lrrrrrrr@{}}
 \toprule
 Stage & Obstacles & Steps/update & Updates & Entropy coef. &
 \(\lambda_\Delta\) & Samples/update & Environment steps\\
 \midrule
 1: bootstrap & 30 & 128 & 2,010 & \(1.0{\times}10^{-3}\) & 0.05
 & 131,072 & 263,454,720\\
 2: target density & 50 & 128 & 2,010 & \(1.0{\times}10^{-3}\) & 0.10
 & 131,072 & 263,454,720\\
 3: stabilization & 60 & 256 & 2,010 & \(5.0{\times}10^{-4}\) & 0.10
 & 262,144 & 526,909,440\\
 \midrule
 Total & -- & -- & 6,030 & -- & -- & -- & 1,053,818,880\\
 \bottomrule
 \end{tabular}%
 }
\end{table*}

\begin{table}[t]
 \centering
 \small
 \setlength{\tabcolsep}{3.5pt}
 \caption{Stage-invariant training settings.}
 \label{tab:training_constants}
 \begin{tabular}{@{}
 >{\raggedright\arraybackslash}p{0.61\columnwidth}
 >{\raggedright\arraybackslash}p{0.32\columnwidth}@{}}
 \toprule
 Setting & Value\\
 \midrule
 Simulator time step & \(0.016\,\mathrm{s}\)\\
 Parallel environments & 1,024\\
 Maximum episode length & 1,500 steps\\
 PPO epochs/update & 10\\
 Minibatches/epoch & 64\\
 Feature/actor/critic learning rate & \(10^{-4}\)\\
 Adam \(\beta_1,\beta_2,\epsilon\) & \(0.9,0.999,10^{-8}\)\\
 PPO actor/critic clip & 0.1 / 0.1\\
 Critic loss coefficient & 1.0\\
 GAE \(\gamma,\lambda\) & 0.99, 0.95\\
 Maximum gradient norm & 5\\
 Huber transition & 10\\
 Value-normalization decay & 0.995\\
 \bottomrule
 \end{tabular}
\end{table}

The largest concentration scale is \(c_t=102\), and the corresponding total
Beta concentration is \(\alpha_t+\beta_t=104\). The sample counts in
Table~\ref{tab:curriculum} are read from the completed checkpoints rather than
estimated from wall-clock time.

\subsection{Training curves}
\label{sec:app_training_curves}

\begin{figure*}[t]
 \centering
 \includegraphics[width=\textwidth]{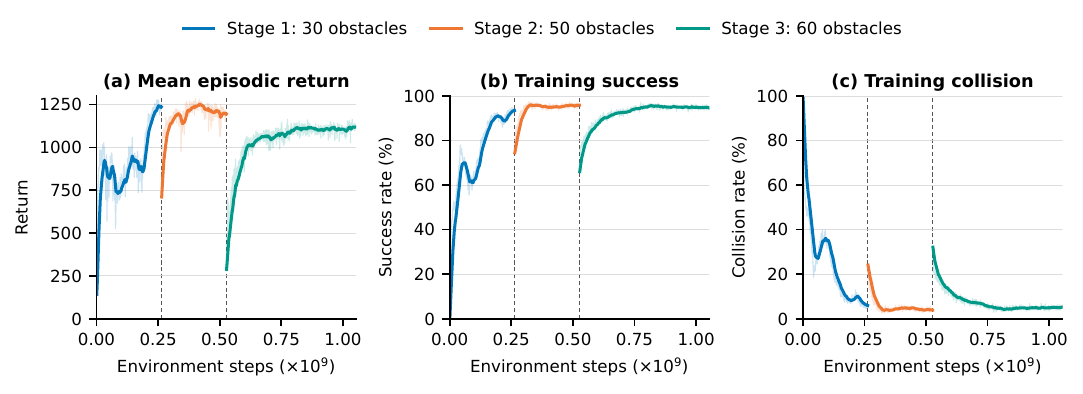}
 \caption{On-policy training curves for the three-stage SPARE campaign.
 (a) Mean cumulative reward per completed episode, (b) training success rate,
 and (c) training collision rate. Faint traces are the raw logged statistics
 over successive blocks of at least 1,024 completed episodes; solid curves are
 exponential moving averages with \(\alpha=0.08\). Vertical dashed lines mark
 the transitions from 30 to 50 and then 60 obstacles. Stage~3 also doubles the
 rollout length from 128 to 256 steps per environment. The single-seed curves
 summarize training dynamics and are distinct from the held-out evaluation
 metrics reported in the main paper.}
 \label{fig:training_curves}
\end{figure*}

Figure~\ref{fig:training_curves} reports the training process of the
checkpoint-linked campaign described above. Return is the cumulative reward
per completed episode, while success and collision use the training
termination rules in Sec.~\ref{sec:app_training_env}. Within each stage,
success increases and collision decreases as the policy adapts to the current
obstacle density; the discontinuities at the stage boundaries coincide with an
increase in environment difficulty. These curves are on-policy training
statistics from seed 42 rather than held-out evaluation results.

\section{Simulation Evaluation Details}
\label{sec:app_simulation}

\subsection{Scene generation and pairing}
\label{sec:app_sim_scenes}

The evaluation workspace is
\(20\,\mathrm{m}\times12\,\mathrm{m}\times10\,\mathrm{m}\). Each unseen
Gazebo map contains 13--15 randomly placed cylindrical and box obstacles and a
\(3\,\mathrm{m}\) obstacle-free buffer around the initial pose. A trial
succeeds when the vehicle crosses \(x=18\,\mathrm{m}\) before collision or the
\(60\,\mathrm{s}\) timeout. This terminal condition is used by the evaluator
only and is not exposed as a target to any controller.

The benchmark defines 600 reported trials: 60 maps, each paired with 10
held-out command streams. The evaluation batch generator samples one
map-generation seed for each map and an input-stream sampling seed for every
map--stream pairing. Because of space limits, complete seed lists and pairings
will be provided in the code repository. Every
method receives the same initial condition, time-indexed command stream, and
map for a given paired trial. For every method and trial, we execute the
simulator twice under the same map--stream pairing and retain one result using
a success-first rule. Commands are generated by the same family described in
Sec.~\ref{sec:app_pilot}, but the evaluation streams are disjoint from the
training playback. The maximum command speed remains \(2.0\,\mathrm{m/s}\).

Success rate and average success time use the termination rule above.
Collision-risk rate is the fraction of executed time for which the nearest
obstacle distance is below \(1\,\mathrm{m}\). Trajectory coverage rate (TCR)
is evaluated at
\(1,2,5\,\mathrm{m}\) using Eq.~\eqref{eq:tcr} and includes failed and timed-out
trials, so a shortened trajectory cannot receive credit for the unexecuted
remainder of its reference.

\subsection{Deployment guard}
\label{sec:app_guard}

All learned methods use deterministic modal actions. The deployment node runs
the policy at \(20\,\mathrm{Hz}\) and bounds each velocity component by the
configured action limit. The final guard monitors LiDAR clearance along the
commanded direction. Its emergency threshold is \(0.20\,\mathrm{m}\): when
the monitored clearance enters this region, the implementation commands a
hover rather than attempting to plan an escape. The unmodified policy command
resumes after clearance rises above the threshold. A distance below
\(0.05\,\mathrm{m}\) is recorded by the deployment interface as a collision
condition. Guarded Execution applies this same final layer directly to the
pilot command.

\subsection{Baseline implementation and tuning}
\label{sec:app_baselines}

\paragraph{Direct and Guarded Execution.}
Direct Execution sends the pilot velocity to the low-level controller.
Guarded Execution differs only by the guard in
Sec.~\ref{sec:app_guard}; it has no learned correction, planner, or recovery
maneuver.

\paragraph{CBF (Guarded).}
This baseline applies a myopic control barrier function safety filter in velocity space to modify the pilot command according to local obstacle constraints, paired with the same \(0.20\,\mathrm{m}\) deployment guard in Sec.~\ref{sec:app_guard} as SPARE. It receives the same local observations and held-out pilot command streams across all 600 paired trials.

\paragraph{NavRL\textsuperscript{\(\dagger\)}.}
This is an adaptation for shared-control comparison, not a claim of exact
reproduction of the original target-navigation system. It receives the same
LiDAR, proprioception, and current pilot command as SPARE and uses the same
encoder, Beta PPO implementation, three-stage training budget, command data,
and deployment guard. Its actor predicts the full action distribution rather
than a residual: the first three actor outputs are passed through a sigmoid to
give the Beta mode. It is optimized with the matched PPO objective for direct
actions. Thus, the comparison isolates a direct policy that treats the changing
pilot command as its local target from the proposed residual assistance policy.

\paragraph{Integrated Planning and Control (IPC).}
We use the final scene-adapted IPC configuration in
Table~\ref{tab:ipc}. The original planner/controller structure is retained,
including its model predictive control (MPC) component, while map size,
discretization, and control limits are set for the benchmark scene and
available computation. IPC is given the live pilot command as its motion
reference; it is not given the hidden evaluation terminal plane.

\begin{table*}[t]
 \centering
 \small
 \setlength{\tabcolsep}{4.0pt}
 \caption{Final IPC configuration used in the simulation comparison. FSM
 denotes finite-state machine.}
 \label{tab:ipc}
 \begin{tabular}{@{}lll@{}}
 \toprule
 Subsystem & Parameter & Value\\
 \midrule
 Control/FSM & update rate; reference speed & \(100\,\mathrm{Hz}\);
 \(2.0\,\mathrm{m/s}\)\\
 Safety corridor & safety distance; path distance & \(0.30\,\mathrm{m}\);
 \(0.10\,\mathrm{m}\)\\
 A* search & grid resolution; local volume & \(0.15\,\mathrm{m}\);
 \(10{\times}10{\times}5\,\mathrm{m}\)\\
 A* search & dynamic/fixed expansion; update period &
 \(0.50/0.30\,\mathrm{m}\); \(5\,\mathrm{s}\)\\
 Occupancy map & resolution; inflation/unknown steps &
 \(0.15\,\mathrm{m}\); 5/3 cells\\
 Occupancy map & ray range; sliding local box &
 \(0.3\)--\(10\,\mathrm{m}\); \(8{\times}8{\times}4\,\mathrm{m}\)\\
 MPC & horizon; step & 15; \(0.10\,\mathrm{s}\)\\
 MPC stage weights & position \(R_p\); input continuity
 \(R_{u,\mathrm{con}}\) & \(200;0.2\)\\
 MPC terminal weights & position/velocity/acceleration
 \((R_{pN},R_{vN},R_{aN})\) & \(200,100,100\)\\
 MPC limits & velocity; horizontal/vertical acceleration &
 \(\pm3\,\mathrm{m/s}\); \(\pm15/[-10,15]\,\mathrm{m/s^2}\)\\
 MPC limits & jerk & \(\pm50\,\mathrm{m/s^3}\)\\
 \bottomrule
 \end{tabular}
\end{table*}

NavRL\textsuperscript{\(\dagger\)} uses the matched PPO budget specified above.
The active IPC scene, discretization, compute, and controller parameters used
in evaluation are listed in Table~\ref{tab:ipc}.

\section{Physical Flight Setup}
\label{sec:app_real}

\subsection{System and policy inputs}
\label{sec:app_real_system}

The physical evaluation uses the same feed-forward actor trained entirely in
Isaac Sim, with no real-world gradient update or policy adaptation. A
motion-capture system supplies pose and odometry. The tracked pose is also
raycast against the laboratory obstacle model to construct the same
\(1\times36\times4\), \(4\,\mathrm{m}\)-range LiDAR-equivalent tensor used in
simulation. This conversion is part of the sensing interface: global pose,
obstacle coordinates, and the structured map are not concatenated to the
policy observation.

Pilot inputs are read from the radio-control interface at \(30\,\mathrm{Hz}\);
the policy and velocity-command interface run at \(20\,\mathrm{Hz}\). The
deployment launch configuration limits horizontal commands to
\(0.5\,\mathrm{m/s}\) and uses a joystick deadband of 0.05. For the reported
planar flights, vertical pilot and policy commands are set to zero and the
low-level flight controller maintains a fixed altitude. A
\(\pm3\,\mathrm{m}\) horizontal geofence and \(0.5\)--\(3.0\,\mathrm{m}\)
altitude envelope provide experiment-level bounds. Commands are sent to the PX4
autopilot through MAVROS, a bridge between autopilots and the Robot Operating
System (ROS), using its raw-setpoint interface.

\subsection{Venue and scenarios}
\label{sec:app_real_scenes}

\begin{figure*}[t]
 \centering
 \begin{minipage}[t]{0.44\textwidth}
  \centering
  \includegraphics[width=\linewidth]{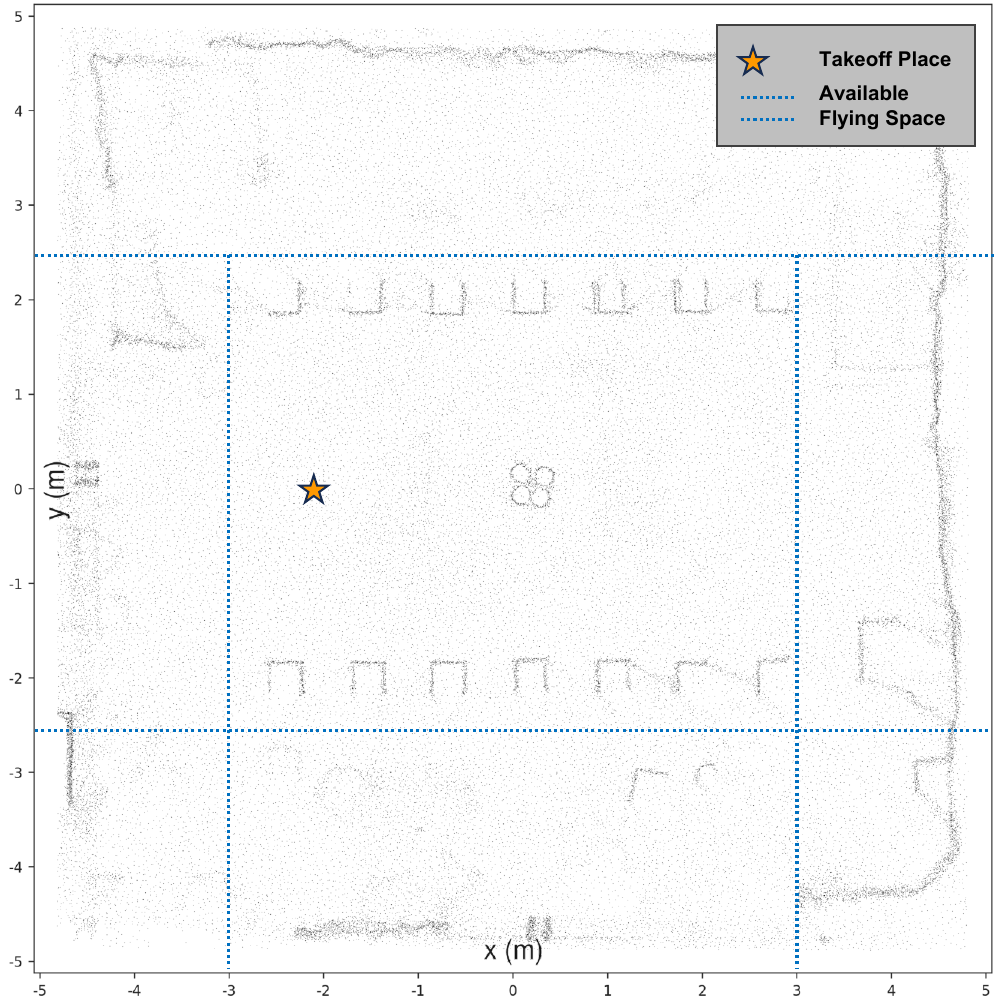}
  \par\vspace{1mm}
  \textbf{(a) Scenario 1}
 \end{minipage}
 \hfill
 \begin{minipage}[t]{0.44\textwidth}
  \centering
  \includegraphics[width=\linewidth]{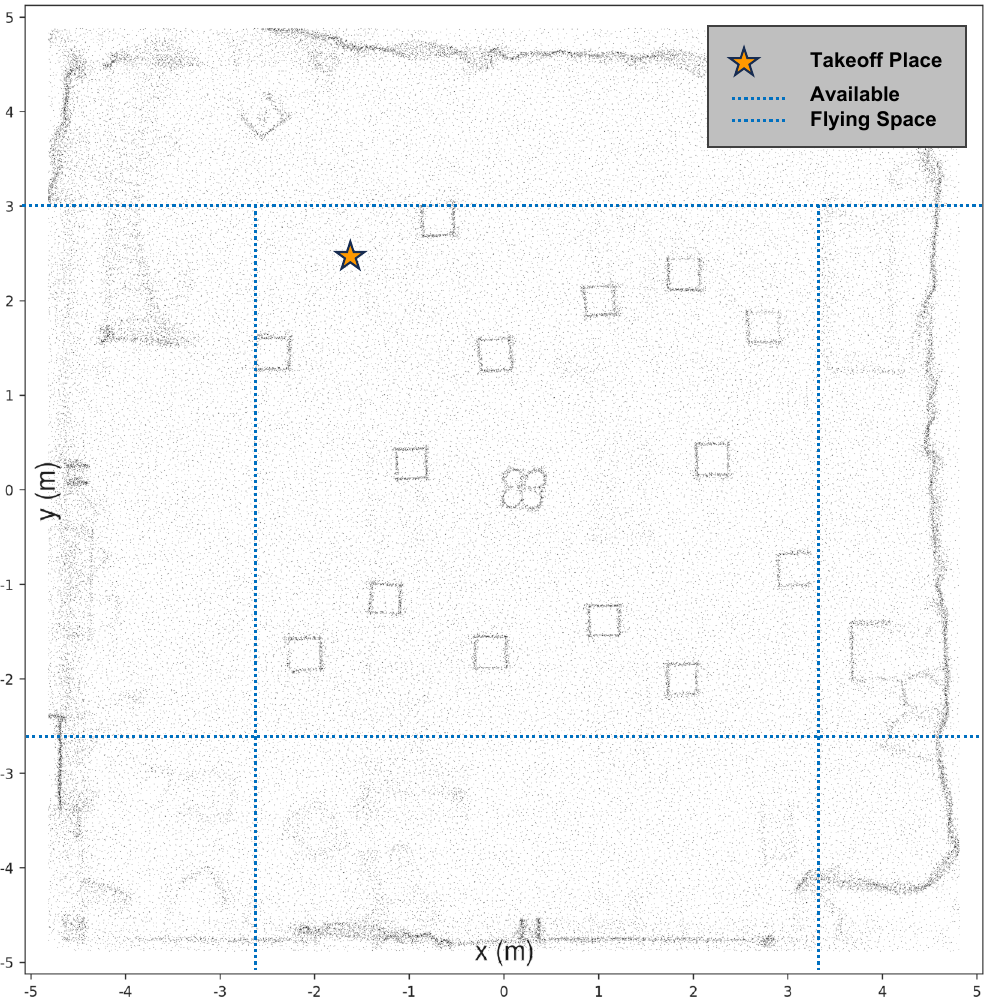}
  \par\vspace{1mm}
  \textbf{(b) Scenario 2}
 \end{minipage}
 \caption{Top-down point-cloud views of the two real-world scenes used for
 physical-flight evaluation: (a) detour and command recovery and (b)
 successive conflicts. The star marks the takeoff position, and the blue
 dotted boundary indicates the available flying space.}
 \label{fig:real_scene_point_clouds}
\end{figure*}

Flights take place in a \(6\,\mathrm{m}\times5\,\mathrm{m}\) indoor area.
The two layouts are designed to test complementary local conflicts rather than
global route following. Figure~\ref{fig:real_scene_point_clouds} shows
top-down point-cloud views of the two corresponding real-world scenes.

\paragraph{Scenario 1: detour and command recovery.}
A central obstacle is placed directly along the initially requested motion.
The pilot maintains a command that would intersect the obstacle. The desired
behavior is a local lateral correction with sufficient clearance, followed by
movement back toward the requested direction once the conflict has passed.

\paragraph{Scenario 2: successive conflicts.}
The obstacle field contains several dense regions and a narrow gap. The pilot
issues three successive changes in command direction, including the final
change while the direct view is occluded. This scenario tests whether the policy can release one correction and respond to the next command rather than committing to a precomputed route.

Separate Direct Execution flights with comparable manual inputs are used as a
qualitative reference. As in simulation, the real-flight comparison does not
provide SPARE with a destination or reference path; only the current command,
local LiDAR-equivalent observation, and proprioceptive state enter the actor.

\section{Interactive User Study Details}
\label{sec:app_user_study}

The exploratory interactive simulation study in Sec.~\ref{sec:user_study} involved 10 human participants (6 novices and 4 experienced UAV operators). Each participant completed three trials per method in fixed cluttered tunnel environments under SPARE, guarded CBF, and IPC. After evaluating each condition, participants rated their overall teleoperation experience on a 7-point Likert scale (1: strongly disagree, 4: neutral, 7: strongly agree) using the following three prompts:
\begin{itemize}
    \item \emph{Control} (\(\uparrow\)): ``Under this assistance mode, the quadrotor moved as I intended without acting against my intent.''
    \item \emph{Safety} (\(\uparrow\)): ``Under this assistance mode, the quadrotor could avoid obstacles reliably without requiring active avoidance maneuvers from me.''
    \item \emph{Effort} (\(\downarrow\)): ``Completing the task required substantial operating effort.''
\end{itemize}
To summarize overall user preference across the three dimensions, we define the composite score as \(\text{Control} + \text{Safety} + (8 - \text{Effort})\), which ranges from 3 to 21 (higher is better). Table~\ref{tab:user_study} in the main paper reports the mean and median for each individual item along with the mean and standard deviation of the composite score across all 10 participants.

\FloatBarrier
\end{document}